\documentclass[10pt,twocolumn,letterpaper]{article}

\usepackage[pagenumbers]{cvpr} % To force page numbers, e.g. for an arXiv version
\usepackage{microtype}

\renewcommand{\paragraph}[1]{%
  \par\vspace{0.3em}\noindent\textbf{#1}\enspace\ignorespaces
}

\definecolor{cvprblue}{rgb}{0.21,0.49,0.74}
\usepackage[pagebackref,breaklinks,colorlinks,allcolors=cvprblue]{hyperref}

\def\confName{CVPR}
\def\confYear{2027}

\usepackage{booktabs}
\usepackage{multirow}

\title{SIMB: Self-Improving Cross-Modal Distillation via a Mixture-of-Bridges without Forgetting}

\author{
Donghwan Chi$^{1\dagger}$\quad
Yongjin Kim$^{1}$\quad
Erdembileg Davaasuren$^{1}$\quad
Hyomin Kim$^{1}$\quad
Seohwan Yun$^{1}$\quad
Yoonjin Oh$^{1}$\\
Min-Jun Kim$^{2}$\quad
Yu-Jung Heo$^{2}$\quad
Wonjun Oh$^{3}$\quad
Sungwoong Kim$^{1*}$\\[4pt]
$^{1}$Korea University\quad
$^{2}$Korea Telecom Research\quad
$^{3}$KAIST\\[2pt]
{\small $^{\dagger}$\texttt{zheedong@korea.ac.kr}\quad
$^{*}$\texttt{swkim01@korea.ac.kr} (corresponding author)}
}

\begin{document}
\maketitle
\begin{abstract}
Multimodal large language models (MLLMs) have evolved into Omni MLLMs that understand and generate text, images, and speech.
However, extending an existing MLLM with a new modality often causes catastrophic forgetting, degrading its existing capabilities.
Moreover, the growing number of input-output modality combinations makes it difficult to collect sufficient paired training data for each combination.
As a result, an MLLM extended with new modalities struggles with cross-modal alignment in tasks such as speech-to-image (S2I) generation, where speech-image pairs are scarce, despite better performance on speech-to-text (S2T) and text-to-image (T2I) generation.
To address these challenges, we propose \textbf{SIMB}, a \textbf{\underline{S}}elf-\textbf{\underline{I}}mproving Cross-Modal Distillation method via a \textbf{\underline{M}}ixture-of-\textbf{\underline{B}}ridges without Forgetting for Omni MLLMs.
Its \textbf{Mixture-of-Bridges} (MoB) architecture connects frozen modality experts through separate learnable bridges, enabling new modality combinations without degrading existing capabilities.
To extract more informative supervision from limited paired data, \textbf{Cross-Modal Self-Distillation} uses the experts' well-trained pathways as teachers and new cross-modal pathways formed through learnable bridges as students, aligning the students with the teachers' output distributions.
\textbf{Difficulty-Aware Dynamic Self-Augmentation} further alleviates data scarcity by generating additional training samples and dynamically selecting those with large teacher--student discrepancies.
Extensive experiments show that SIMB preserves existing capabilities, outperforms competing models on data-scarce cross-modal tasks, and matches or surpasses cascaded inference without intermediate text conversion.
\end{abstract}

\begin{figure*}[t]
    \centering
    \includegraphics[width=\textwidth]{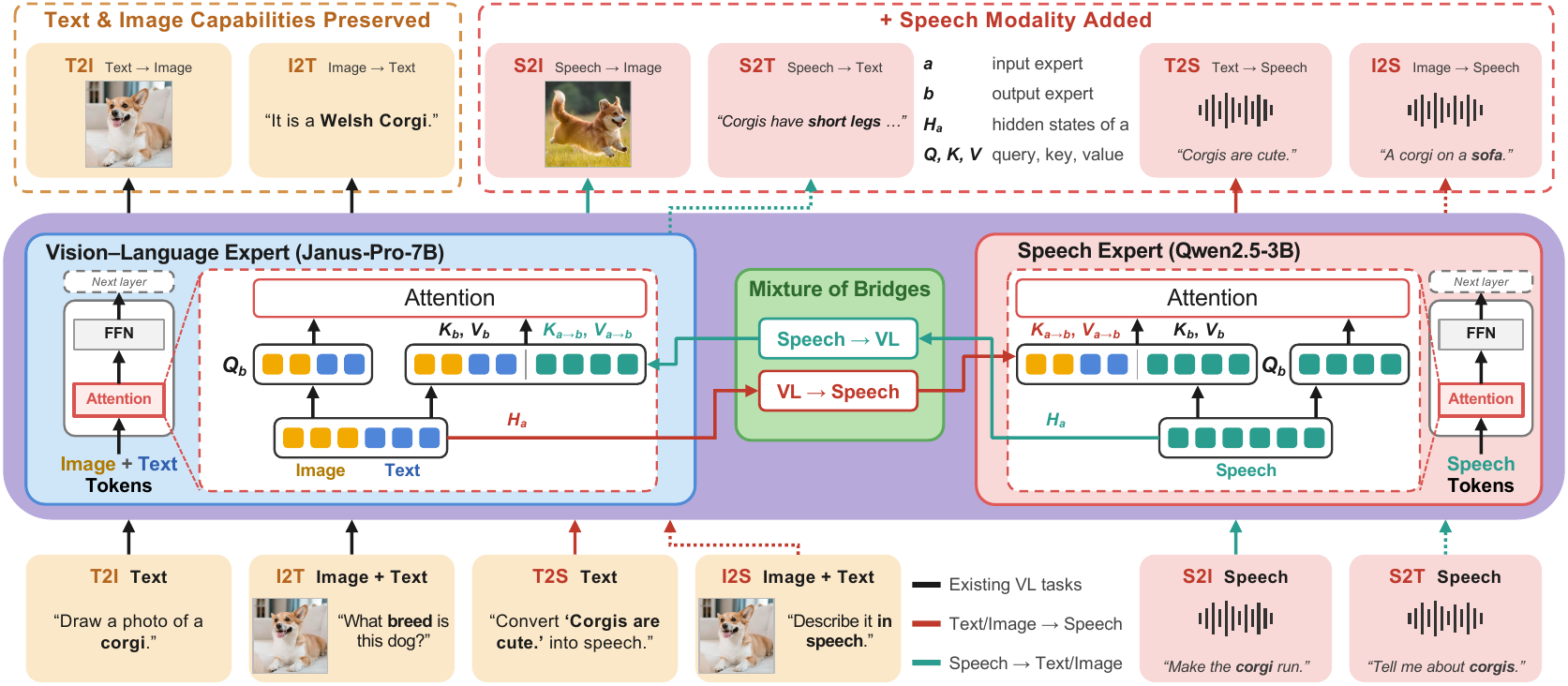}
    \caption{
        Overview of SIMB and our Mixture-of-Bridges (MoB) architecture.
        MoB connects a frozen vision-language MLLM with a speech expert through learnable bidirectional bridges, enabling cross-modal interactions.
        SIMB preserves the original image understanding and generation capabilities while extending the model to support speech understanding and generation across input-output modality combinations.
    }
    \label{fig:overview}
\end{figure*}

\section{Introduction}
\label{sec:introduction}
With recent advances in multimodal large language models (MLLMs)~\citep{qwen38,wang2025internvl3,zeng2026glm,team2026kimi,deepseekai2026deepseekv4}, research has progressed from models handling a single input or output modality to Omni MLLMs~\citep{cheng2026ar,cui2026minicpm,kim2026dynin,team2026hyperclova,luo2026next,team2026qwen3,wang2025mio,ai2025ming,zhan2024anygpt} capable of understanding and generating diverse modalities, including text, images, and speech.
However, when attempting to integrate new modalities into pretrained MLLMs, the integration process often leads to catastrophic forgetting~\citep{zhang2025merge,wei2025mitigating}, degrading previously acquired understanding and generation capabilities.
As a result, existing approaches~\citep{yu2024llms,fu2025vita} face a trade-off between preserving previously acquired capabilities and integrating new modalities, requiring extensive multimodal retraining to mitigate performance degradation at the cost of substantial data and computational resources.

In addition to catastrophic forgetting, extending an MLLM with new modalities rapidly increases the number of input-output modality combinations, making it difficult to collect sufficient paired data for each.
For example, adding speech to a text-image model introduces five new combinations, such as speech-to-image (S2I) generation, for which paired data remain scarce.
As a result, the extended model struggles with S2I generation despite its relatively better performance on speech-to-text (S2T) and text-to-image (T2I) generation.
This highlights the need to learn new cross-modal capabilities without relying on extensive paired data.

To address these challenges, we propose \textbf{SIMB}, a \textbf{\underline{S}}elf-\textbf{\underline{I}}mproving Cross-Modal Distillation method via a \textbf{\underline{M}}ixture-of-\textbf{\underline{B}}ridges without Forgetting for Omni MLLMs.
Specifically, Mixture-of-Bridges (MoB) connects a frozen MLLM with a modality-specific expert through learnable bridges, enabling cross-modal interactions while preserving the pretrained MLLM's original capabilities.
For example, when extending an MLLM capable of image understanding and generation to support speech, MoB connects it to a speech expert through learnable bridges, enabling speech understanding and generation without degrading the MLLM's existing image capabilities.

To extract more informative supervision from limited paired data than training solely on the single target output of each sample, we introduce \textbf{Cross-Modal Self-Distillation}, which uses the model's well-trained pathways as teachers (e.g., T2I for S2I), enabling the student to learn the teacher's output distributions for each sample.
Here, we use two self-distillation objectives that differ in the prefixes under which these distributions are matched.
\textbf{Teacher-Output Distillation} matches these distributions under teacher-generated prefixes, while \textbf{Student-Output Distillation} matches them under student-generated prefixes to guide the student in its own generation contexts.
To further alleviate data scarcity, we also propose \textbf{Difficulty-Aware Dynamic Self-Augmentation}, which self-generates additional cross-modal training samples and dynamically selects them according to teacher--student discrepancy, focusing training on cases where the student has not yet matched the teacher.

Extensive experiments demonstrate that SIMB fully preserves the original capabilities of pretrained MLLMs while significantly improving performance on newly introduced cross-modal tasks with limited paired training data.
Notably, SIMB achieves performance comparable to cascaded inference that chains the model's well-trained pathways, such as performing S2I by first converting speech into text with S2T and then generating an image from that text with T2I, and even surpasses it on some metrics while generating outputs directly without such cascading.

Our main contributions are summarized as follows:

\begin{itemize}
    \item We propose \textbf{SIMB}, an Omni MLLM built upon \textbf{MoB}, enabling seamless integration of new modalities while fully preserving the original capabilities of existing MLLMs.

    \item We introduce a self-improving training method consisting of \textbf{Cross-Modal Self-Distillation}, which leverages well-trained cross-modal capabilities to learn new modality combinations, and \textbf{Difficulty-Aware Dynamic Self-Augmentation}, which dynamically augments training data to target cases where the student struggles.

    \item Extensive experiments demonstrate that \textbf{SIMB} fully preserves existing modality capabilities while achieving superior performance on previously undertrained cross-modal tasks with scarce paired data.
\end{itemize}

\begin{figure*}[t]
    \centering
    \includegraphics[width=\textwidth]{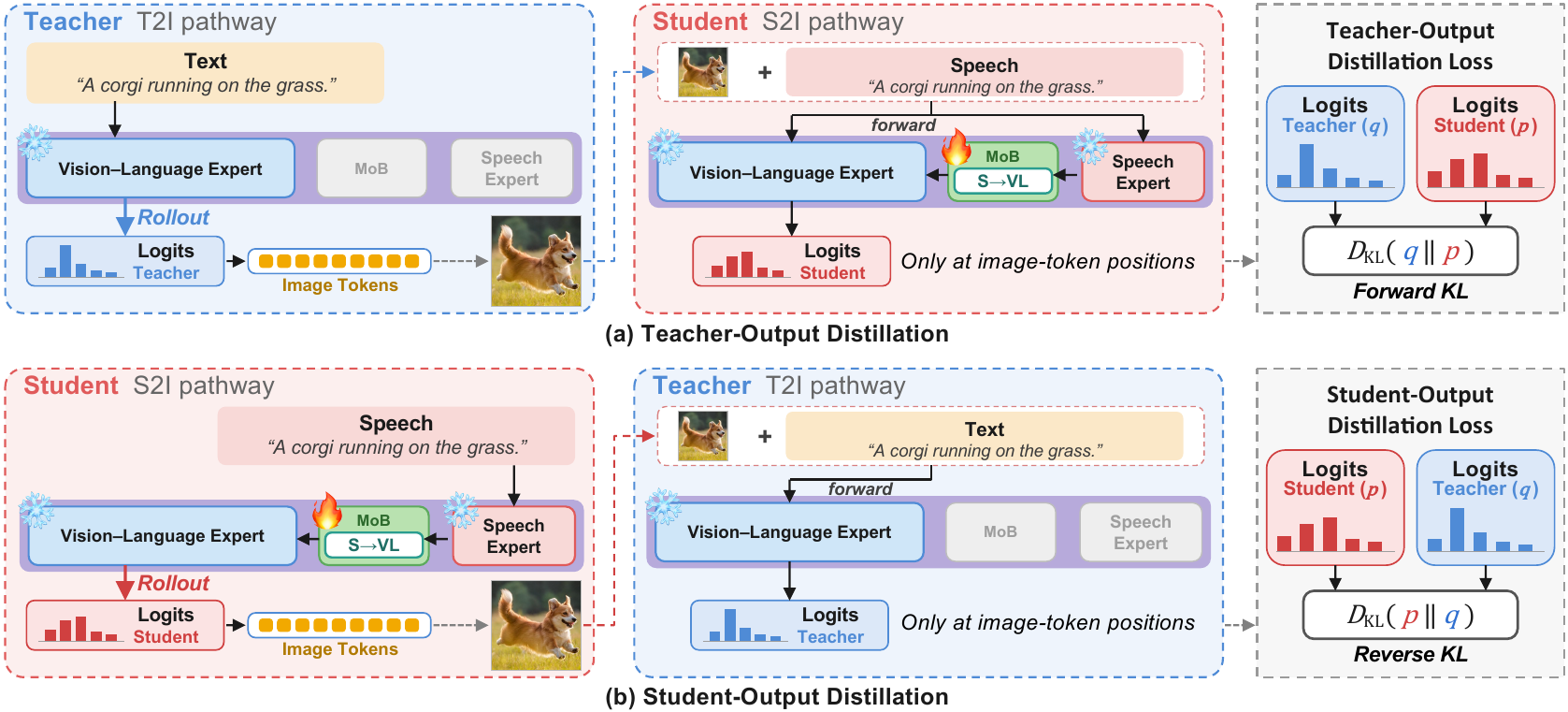}
    \caption{
        Overview of the proposed Cross-Modal Self-Distillation.
        (a) Teacher-Output Distillation transfers knowledge from the well-trained text-to-image (T2I) pathway to the speech-to-image (S2I) pathway using teacher-generated outputs.
        (b) Student-Output Distillation uses student-generated rollouts and teacher supervision to correct student prediction errors.
        Both methods optimize the learnable bridges while preserving the pretrained MLLM.
    }
    \label{fig:cross_modal_distillation}
\end{figure*}

\section{Related Work}
\label{sec:related_work}

\paragraph{Omni MLLMs.}
Existing Omni MLLMs can be broadly categorized into two architectural approaches.
Unified approaches integrate multiple modalities within a shared backbone, employing autoregressive modeling~\cite{zhan2024anygpt,wang2025mio,cheng2026ar,team2026hyperclova} or diffusion-based modeling~\cite{luo2026next,kim2026dynin} for multimodal understanding and generation.
In contrast, modular approaches combine specialized components for different modalities to support multimodal perception, generation, and interaction~\cite{ai2025ming,team2026qwen3,cui2026minicpm}.
Despite these advances, integrating new modalities can degrade existing capabilities and requires sufficient paired training data for new cross-modal tasks.
SIMB integrates an additional modality through learnable bridges while preserving the pretrained experts and their existing pathways, and uses their capabilities to learn new modality combinations from limited paired data.

\paragraph{Mixture-of-Transformers.} 
Mixture-of-Transformers (MoT)~\cite{liang2024mixture} introduces modality-specific Transformer parameters to reduce interference between modalities and improve multimodal training efficiency.
Building on this paradigm, BAGEL~\cite{deng2025emerging} jointly trains image understanding and generation experts through shared attention.
Bridge~\cite{wang2025growing} extends pretrained MLLMs with image generation capabilities by freezing the understanding expert and training an additional generation expert through layer-wise shared attention.
HBridge~\cite{wang2026hbridge} further integrates heterogeneous pretrained experts by projecting their attention representations into the understanding expert's space and selectively connecting intermediate Transformer layers.
Unlike MoT, where all modality combinations interact through the experts’ shared native attention projections, SIMB's MoB introduces a pathway-specific bridge that maps the input expert’s hidden states into the output expert’s key and value spaces.
New pathways can therefore be trained independently without modifying the experts or previously learned bridges.

\paragraph{Self-Distillation.}
Recent self-distillation approaches construct stronger teachers from the model itself to improve student performance.
One direction leverages privileged information to construct stronger teachers~\cite{snell2022learning,shenfeld2026self,zhao2026self,hubotter2026reinforcement}.
Another direction, particularly in multimodal learning, utilizes well-trained modality combinations as teachers to improve less capable ones.
Self-KD~\cite{hu2025investigating} transfers knowledge from image-text-to-text to image-speech-to-text tasks, while CORD~\cite{hu2026cord} transfers text-to-text reasoning capabilities to speech-to-text reasoning. 
% In SIMB, self-distillation trains only the bridges dedicated to new modality combinations, while MoB preserves the well-trained pathways as fixed internal teachers.
Unlike these approaches, where teacher and student share parameters and the teacher drifts as the student is trained, SIMB updates only the bridges of the new modality combinations; with MoB, the teacher pathways stay completely frozen during self-distillation and serve as fixed internal teachers.

\begin{figure*}[t]
    \centering
    \includegraphics[width=\textwidth]{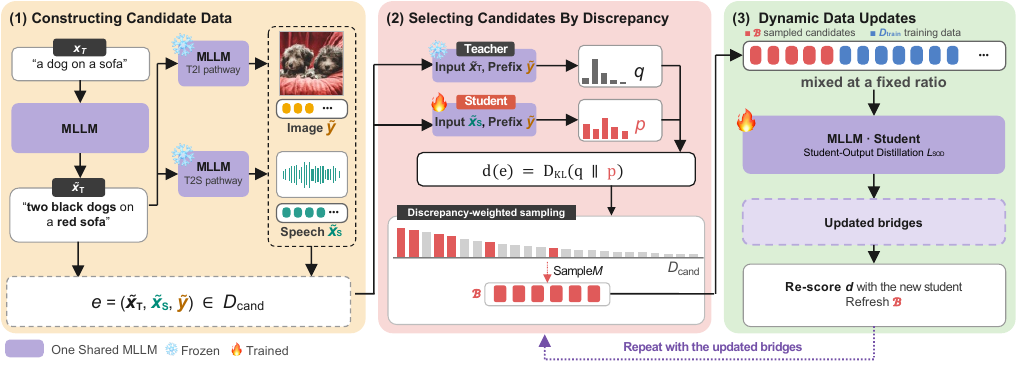}
    \caption{
        Overview of Difficulty-Aware Dynamic Self-Augmentation, illustrated for S2I generation.
        The model constructs candidate examples using its existing capabilities and scores teacher--student discrepancies under stored teacher-generated prefixes.
        Selected candidates supplement the base data during Student-Output Distillation, and their scores and the training buffer are refreshed as the student is updated.
    }
    \label{fig:self_augmentation}
\end{figure*}
\section{Method}
\label{sec:method}

We introduce \textbf{SIMB}, an Omni MLLM that seamlessly integrates new modalities while fully preserving the existing MLLM's capabilities.
As illustrated in Figure~\ref{fig:overview}, SIMB employs a \textbf{Mixture-of-Bridges (MoB)} architecture that connects a frozen MLLM as an expert with additional modality-specific experts through learnable bridges.
While pretrained MLLMs can generally be extended to arbitrary modalities through MoB, in SIMB, the pretrained MLLM serves as a vision-language expert capable of image understanding and generation, and a speech expert is introduced to enable speech understanding and generation.
To effectively train MoB with limited paired data, SIMB employs a self-improving training method combining \textbf{Cross-Modal Self-Distillation} and \textbf{Difficulty-Aware Dynamic Self-Augmentation}.

\subsection{Mixture-of-Bridges}
\label{sec:mob}

MoB consists of a set of learnable bridges that enable interactions between modality experts.
Each bridge employs separate MLPs for key and value projections at each Transformer layer, mapping the hidden states of the input modality expert into the corresponding key and value spaces of the output modality expert.
We use the term \emph{pathway} to denote the route by which a model produces an output modality from its input modalities, either directly (e.g., speech-to-image, S2I) or through intermediate modalities (e.g., speech-to-text-to-image, S2T2I).

As illustrated in Figure~\ref{fig:overview}, in the image-to-speech (I2S) pathway of SIMB, the VL-to-speech bridges project the hidden states of image tokens from the vision--language (VL) expert into the speech expert's key and value spaces.
These projected keys and values are concatenated with those of the speech expert, allowing speech tokens to attend to visual information.

Formally, let $a$ and $b$ denote the input and output modality experts, respectively.
Let $H_a$ denote the hidden states of the input expert, with the Transformer layer index omitted for clarity.
The bridge mappings $B^K_{a\rightarrow b}$ and $B^V_{a\rightarrow b}$ project $H_a$ into the key and value spaces of the output expert as follows:
\begin{equation}
\begin{aligned}
K_{a\rightarrow b}
    &= B^K_{a\rightarrow b}(H_a), \\
V_{a\rightarrow b}
    &= B^V_{a\rightarrow b}(H_a).
\end{aligned}
\label{eq:bridge_kv}
\end{equation}
The projected keys and values are concatenated with the output expert's keys and values to compute its attention:
\begin{equation}
O_b = \operatorname{Attention}\bigl(
    Q_b,
    [K_b;K_{a\rightarrow b}],
    [V_b;V_{a\rightarrow b}]
\bigr).
\label{eq:bridge_attention}
\end{equation}
Here, $Q_b$, $K_b$, and $V_b$ are obtained from the output
expert's attention projections, and $[\,;\,]$ denotes
concatenation along the token dimension.
The same formulation applies to interactions between any pair of modality experts through their corresponding bridges.

% It is noted that the previous MoT obtains the attention output $O_b$ through $\operatorname{Attention}(Q_b,[K_b;K_a],[V_b;V_a])$, without the bridge mappings $B^K_{a\rightarrow b}$ and $B^V_{a\rightarrow b}$.
% Since these interactions rely on the experts' native attention projections, they cannot be trained independently of the existing pathways.
% In contrast, SIMB's MoB architecture trains only new pathway-specific bridges while freezing the experts and existing bridges, preserving previously learned capabilities.
% Bridge configurations and implementation details are provided in Appendix~\ref{app:impl_bridge}, with further ablations in Appendix~\ref{app:exp_bridge}.

% Unlike our method, MoT~\cite{liang2024mixture} computes the attention output as $O_b = \operatorname{Attention}(Q_b,[K_b;K_a],[V_b;V_a])$, where $K_a = W^K_a H_a$ and $V_a = W^V_a H_a$ are obtained from expert $a$’s native attention projections, the same projections used by expert $a$’s own pathways.
% Learning a new cross-modal interaction therefore requires updating these shared projections, which alters the behavior of existing pathways and causes forgetting, whereas freezing them leaves no parameters to learn the interaction.
% MoB instead introduces dedicated mappings $B^K_{a\rightarrow b}$ and $B^V_{a\rightarrow b}$ that are separate from the native projections, so new modalities can be trained while the experts remain frozen.
% Bridge configurations and implementation details are provided in Appendix~\ref{app:impl_bridge}, with further ablations in Appendix~\ref{app:exp_bridge}.

Unlike our method, MoT~\cite{liang2024mixture} computes the attention output as $O_b = \operatorname{Attention}(Q_b,[K_b;K_a],[V_b;V_a])$, where $K_a = W^K_a H_a$ and $V_a = W^V_a H_a$ are obtained from expert $a$'s native attention projections, the same projections used by expert $a$'s own pathways.
This poses no problem when a newly initialized expert is trained to attend to a frozen one.
However, when both experts already have well-trained pathways to preserve, as in our setting, learning a new cross-modal interaction requires updating these shared projections, which alters the behavior of existing pathways, whereas freezing them leaves no parameters to learn the interaction.
MoB instead introduces dedicated mappings $B^K_{a\rightarrow b}$ and $B^V_{a\rightarrow b}$ that are separate from the native projections, so new pathways can be trained while both experts remain frozen.
Bridge configurations and implementation details are provided in Appendix~\ref{app:impl_bridge}, with further ablations in Appendix~\ref{app:exp_bridge}.

\subsection{Cross-Modal Self-Distillation}
\label{sec:cross_modal_distillation}

In MoB, a new cross-modal pathway such as S2I is formed by connecting the speech expert to the VL expert through newly introduced bridges, and only these bridges are trained.
A straightforward approach is to train these bridges on external paired data, such as speech--image pairs, to predict the ground-truth token at each position of the target output.
However, such data reveal only one correct output for each input, whereas the frozen experts can provide more informative supervision, such as next-token probability distributions over the entire output vocabulary at each position.

We therefore introduce Cross-Modal Self-Distillation, which uses the model’s well-trained pathways as teachers for the new cross-modal pathways formed by the learnable bridges.
Specifically, the teacher and the student receive the same content in different modalities, and the student is trained to produce the same output distribution as the teacher.
This provides the newly introduced bridges with more informative supervision as soft targets over all possible output tokens, rather than one-hot targets of the single correct output, enabling effective learning even with limited paired data.
For example, in SIMB, the well-trained T2I pathway serves as the teacher to supervise the direct S2I pathway, as both generate image tokens through the same frozen VL expert.

Let $(x_T,x_S)$ denote paired teacher and student inputs from different modalities that convey the same semantic content and are expected to produce consistent outputs.
Let $q$ and $p$ denote the conditional output distributions of the frozen teacher and trainable student pathways, respectively.
For an output sequence $y=(y_1,\ldots,y_N)$, let $y_{<t}=(y_1,\ldots,y_{t-1})$ denote the prefix preceding the $t$-th token.
For each token $v$ in the output vocabulary $\mathcal{V}$, we define the teacher's and student's probabilities at time $t$ under the shared prefix as
\begin{equation}
\begin{aligned}
q_t^{y_{<t}}(v) &:= q(v \mid x_T,y_{<t}), \\
p_t^{y_{<t}}(v) &:= p(v \mid x_S,y_{<t}).
\end{aligned}
\label{eq:distribution_notation}
\end{equation}

\paragraph{Teacher-Output Distillation.}
Teacher-Output Distillation aligns the new cross-modal pathways under teacher-generated prefixes.
For example, in Figure~\ref{fig:cross_modal_distillation}(a), the T2I teacher generates a target image-token sequence that provides both the prefixes and token-level supervision for training the S2I student.
Let $\bar{y}\sim q$ denote the teacher-generated output sequence conditioned on $x_T$.
Both pathways receive the same prefix $\bar{y}_{<t}$, and we match their next-token distributions using forward KL divergence:
\begin{equation}
\begin{aligned}
\mathcal{L}_{\mathrm{TOD}}
={}&
\mathbb{E}_{\bar{y} \sim q}
\Biggl[
\frac{1}{|\bar{y}|}
\sum_{t=1}^{|\bar{y}|}
D_{\mathrm{KL}}\!\left(
q_{t}^{\bar{y}_{<t}}
\,\middle\|\,
p_{t}^{\bar{y}_{<t}}
\right)
\Biggr].
\end{aligned}
\label{eq:tod}
\end{equation}
Here, $|\bar{y}|$ is the number of valid output tokens.
Forward KL weights the token-level discrepancy by the teacher distribution.
It therefore penalizes the student for assigning low probability to tokens that the teacher considers likely, encouraging the student to cover all plausible tokens under the teacher.
No gradients are propagated through the teacher distribution $q$, which remains unchanged during training. 

\paragraph{Student-Output Distillation.}
Teacher-Output Distillation trains the student only on teacher-generated prefixes, whereas at inference the student conditions on its own previously generated tokens.
To reduce this mismatch, Student-Output Distillation trains the same bridges on prefixes generated by the student itself.

As illustrated in Figure~\ref{fig:cross_modal_distillation}(b), the student generates a sequence $\hat{y}$ conditioned on $x_S$, and the teacher predicts the next-token distribution at each resulting prefix conditioned on $x_T$.
Let $\hat{y}\sim p$ denote the student-generated sequence conditioned on $x_S$, whose prefixes $\hat{y}_{<t}$ are used to evaluate both distributions.
Following prior works~\cite{agarwal2024onpolicydistillationlanguagemodels,gu2023minillm}, we align their distributions using reverse KL:
\begin{equation}
\begin{aligned}
\mathcal{L}_{\mathrm{SOD}}
={}&
\mathbb{E}_{\hat{y}\sim p}
\Biggl[
\frac{1}{|\hat{y}|}
\sum_{t=1}^{|\hat{y}|}
D_{\mathrm{KL}}\!\left(
p_{t}^{\hat{y}_{<t}}
\,\middle\|\,
q_{t}^{\hat{y}_{<t}}
\right)
\Biggr].
\end{aligned}
\label{eq:sod}
\end{equation}
We stop gradient propagation through the sampled tokens and teacher distributions, and update the bridges through the student distributions recomputed at these prefixes.
A comparison with forward KL is provided in Appendix~\ref{app:exp_kl}.

We combine Teacher-Output Distillation and Student-Output Distillation through a weighted objective:
\begin{equation}
\mathcal{L}
=
(1-\alpha)\mathcal{L}_{\mathrm{TOD}}
+
\alpha\mathcal{L}_{\mathrm{SOD}},
\label{eq:combined_distillation}
\end{equation}
where $\alpha$ controls the relative contribution of Student-Output Distillation.
In practice, we anneal $\alpha$ throughout training, so that training initially emphasizes teacher-generated prefixes and shifts toward student-generated prefixes.

Across both objectives, only the dedicated bridge parameters are updated.
In SIMB, MoB keeps the experts and established pathways frozen, preserving the teacher's capabilities throughout training.
% At inference, each new pathway directly generates the requested output modality without invoking the teacher pathway or producing intermediate text.

\subsection{Difficulty-Aware Dynamic Self-Augmentation}
\label{sec:self_augmentation}

To further address the scarcity of paired training data for certain modality combinations, we introduce Difficulty-Aware Dynamic Self-Augmentation, which generates additional training samples using the model's well-trained pathways and dynamically selects those with large teacher--student discrepancies during Student-Output Distillation.
As illustrated in Figure~\ref{fig:self_augmentation}, the procedure consists of three stages: candidate data construction, discrepancy-based selection, and dynamic data updates.
Implementation details, including candidate quotas, sampling and buffer refresh, are given in Appendix~\ref{app:impl_dadsa}.

\paragraph{Constructing candidate data.}
Let $\mathcal{D}_{\mathrm{train}}=\{(x_T, x_S, \bar{y})\}$ denote the base training dataset of image--text--speech triplets used for Cross-Modal Self-Distillation.
We choose a training sample $(x_T, x_S, \bar{y}) \in \mathcal{D}_{\mathrm{train}}$ whose teacher input $x_T$ is a text prompt.
From $x_T$, the model itself generates an augmented prompt $\tilde{x}_T$ with diverse content and wording while preserving the style of the original prompts.
We then use the model's well-trained T2I and T2S pathways to generate the corresponding image $\tilde{y}$ and speech $\tilde{x}_S$ from $\tilde{x}_T$, respectively.
The resulting triplets form the candidate dataset $\mathcal{D}_{\mathrm{cand}}$, where each candidate is represented as $e=(\tilde{x}_T,\tilde{x}_S,\tilde{y})$.

% Let $\mathcal{D}_{\mathrm{train}}=\{(x_T, x_S, y)\}$ denote the base training dataset used for Cross-Modal Self-Distillation, from which we sample a text prompt $x_D \sim \mathcal{D}_{\mathrm{train}}$.
% Given $x_D$, the model generates an augmented prompt $x_T$ with diverse content and wording while preserving the style of the original prompts.
% We then use the model's well-trained T2I and T2S pathways to generate a corresponding image $\bar{y}$ and speech $\bar{x}_S$ from $\bar{x}_T$, respectively.
% The resulting image--text--speech triplets form the candidate dataset $\mathcal{D}_{\mathrm{cand}}$, where each candidate is represented as $e=(\bar{x}_T,\bar{x}_S,\bar{y})$.

\begin{table}[t]
\centering
\caption{Speech-to-text (S2T) and text-to-speech (T2S) performance measured by word error rate (WER, \%).
LS-C and LS-O denote LibriSpeech test-clean and test-other, respectively.
SEED denotes SEED-TTS clean.
Lower is better ($\downarrow$).
Bold indicates the best performance in each column.}
\label{tab:asr_tts}
\footnotesize
\setlength{\tabcolsep}{3.5pt}
\renewcommand{\arraystretch}{1}
\begin{tabular}{lccccc}
\toprule
\multirow{2}{*}{Model}
& \multicolumn{2}{c}{S2T ($\downarrow$)}
& \multicolumn{3}{c}{T2S ($\downarrow$)} \\
\cmidrule(lr){2-3} \cmidrule(l){4-6}
& LS-C & LS-O & VCTK & SEED & LibriTTS \\
\midrule
AR-Omni
& 9.4 & -- & 6.5 & -- & -- \\
AnyGPT
& 8.5 & -- & 8.5 & -- & -- \\
Dynin-Omni
& 2.1 & 4.8 & -- & 4.3 & \textbf{2.1} \\
HyperCLOVAX-8B-Omni
& \textbf{1.9} & \textbf{4.5} & -- & -- & 3.1 \\
\midrule
\textbf{SIMB (Ours)}
& 6.4 & 14.3 & \textbf{3.2} & \textbf{2.8} & 3.7 \\
\bottomrule
\end{tabular}
\end{table}
\begin{table*}[t]
\centering
\caption{Comparison of image generation performance across different pathways.
T, S, and I denote text, speech, and image, respectively.
T2I and S2I generate images directly from text and speech, respectively.
S2T2I first transcribes speech using the model's own S2T capability and then generates images from the transcription, without an external ASR model.
CLIP-I is evaluated on COCO.
Higher is better ($\uparrow$).
Bold indicates the best performance among direct S2I pathways.}
\label{tab:image_generation}
\small
\renewcommand{\arraystretch}{1}
\begin{tabular*}{\textwidth}{@{\extracolsep{\fill}}llcccccccc}
\toprule
\multirow{2}{*}{Model}
& \multirow{2}{*}{Pathway}
& \multirow{2}{*}{CLIP-I ($\uparrow$)}
& \multirow{2}{*}{GenEval ($\uparrow$)}
& \multicolumn{6}{c}{T2I-CompBench ($\uparrow$)} \\
\cmidrule(lr){5-10}
& & & & Color & Shape & Texture & Spatial & Non-Sp. & Complex \\
\midrule
\multirow{3}{*}{AR-Omni}
  & T2I   & 0.578 & 17.42 & 0.238 & 0.289 & 0.303 & 0.034 & 0.259 & 0.240 \\
  & S2T2I & 0.554 & 12.53 & 0.202 & 0.232 & 0.214 & 0.008 & 0.261 & 0.218 \\
  & S2I   & 0.454 & 0.90  & 0.074 & 0.081 & 0.101 & 0.000 & 0.164 & 0.099 \\
\cmidrule(lr){1-10}
\multirow{3}{*}{AnyGPT}
  & T2I   & 0.646 & 27.37 & 0.185 & 0.253 & 0.204 & 0.052 & 0.276 & 0.227 \\
  & S2T2I & 0.601 & 15.04 & 0.169 & 0.170 & 0.161 & 0.034 & 0.274 & 0.209 \\
  & S2I   & 0.503 & 6.27  & 0.040 & 0.049 & 0.041 & 0.000 & 0.168 & 0.092 \\
\cmidrule(lr){1-10}
\multirow{3}{*}{Dynin-Omni}
  & T2I   & 0.671 & 82.02 & 0.670 & 0.453 & 0.562 & 0.325 & 0.299 & 0.326 \\
  & S2T2I & 0.654 & 66.14 & 0.580 & 0.365 & 0.490 & 0.203 & 0.297 & 0.312 \\
  & S2I   & 0.525 & 0.97  & 0.069 & 0.118 & 0.128 & 0.000 & 0.196 & 0.130 \\
\cmidrule(lr){1-10}
\multirow{3}{*}{HyperCLOVAX-8B-Omni}
  & T2I   & 0.664 & 44.73 & 0.350 & 0.329 & 0.390 & 0.124 & 0.287 & 0.239 \\
  & S2T2I & 0.657 & 40.18 & 0.349 & 0.293 & 0.371 & 0.081 & 0.286 & 0.224 \\
  & S2I   & 0.519 & 1.22  & 0.011 & 0.032 & 0.025 & 0.000 & 0.196 & 0.091 \\
\midrule
Janus-Pro-7B
  & T2I   & 0.680 & 79.66 & 0.513 & 0.337 & 0.416 & 0.167 & 0.313 & 0.386 \\
\cmidrule(lr){1-10}
SIMB (SFT)
  & S2I   & 0.622 & 28.39 & 0.184 & 0.141 & 0.245 & 0.045 & 0.245 & 0.171 \\
\cmidrule(lr){1-10}
\multirow{3}{*}{\textbf{SIMB (Ours)}}
  & T2I   & 0.680 & 79.66 & 0.513 & 0.337 & 0.416 & 0.167 & 0.313 & 0.386 \\
  & S2T2I & 0.658 & 67.31 & 0.502 & 0.287 & 0.364 & 0.166 & 0.295 & 0.294 \\
  & S2I   & \textbf{0.660} & \textbf{69.86} & \textbf{0.488} & \textbf{0.253} & \textbf{0.454} & \textbf{0.169} & \textbf{0.260} & \textbf{0.224} \\
\bottomrule
\end{tabular*}
\end{table*}

\paragraph{Selecting candidates by teacher--student discrepancy.}
% For each candidate $e=(\bar{x}_T,\bar{x}_S,\bar{y}) \in \mathcal{D}_{\mathrm{cand}}$,
For each candidate $e=(\tilde{x}_T,\tilde{x}_S,\tilde{y}) \in \mathcal{D}_{\mathrm{cand}}$,
we use the well-trained T2I pathway as the teacher and the direct
S2I pathway as the student, conditioned on $\tilde{x}_T$ and $\tilde{x}_S$, respectively.
We measure their discrepancy using the forward KL divergence
between their predictive distributions under the shared
teacher-generated prefix $\tilde{y}_{<t}$:
\begin{equation}
d(\tilde{x}_T,\tilde{x}_S,\tilde{y})
=
\frac{1}{|\tilde{y}|}
\sum_{t=1}^{|\tilde{y}|}
D_{\mathrm{KL}}\!\left(
q_t^{\tilde{y}_{<t}}
\,\middle\|\,
p_t^{\tilde{y}_{<t}}
\right).
\label{eq:selection_score}
\end{equation}
Although training uses Student-Output Distillation, we compute the
forward KL discrepancy under stored teacher-generated prefixes,
as in Teacher-Output Distillation, to avoid the cost of generating student outputs for the entire candidate pool.

After computing the discrepancy, we sample $M$ candidates
from $\mathcal{D}_{\mathrm{cand}}$ to construct the augmentation
buffer $\mathcal{B}$:
\begin{equation}
\mathcal{B}
=
\operatorname{SampleM}_{e \in \mathcal{D}_{\mathrm{cand}}}
d(e),
\label{eq:augmentation_buffer}
\end{equation}
where $\operatorname{SampleM}$ samples $M$ candidates without
replacement, using discrepancy $d(e)$ as sampling weights
while respecting group quotas.
Rather than deterministically taking the top-M candidates, we sample in proportion to the discrepancy, which keeps the focus on high-discrepancy examples while avoiding concentration on a narrow set of extreme cases, such as those caused by imperfect synthesized inputs, and preserving diversity across refresh cycles.

\paragraph{Dynamic data updates.}
We mix the candidates from $\mathcal{B}$
with the base training dataset $\mathcal{D}_{\mathrm{train}}$
at a fixed ratio during Student-Output Distillation.
At fixed training intervals, we recompute the discrepancy scores and update $\mathcal{B}$,
prioritizing candidates with larger teacher--student discrepancies.

% Double Column
\begin{figure*}[t]
    \centering
    \includegraphics[width=\textwidth]{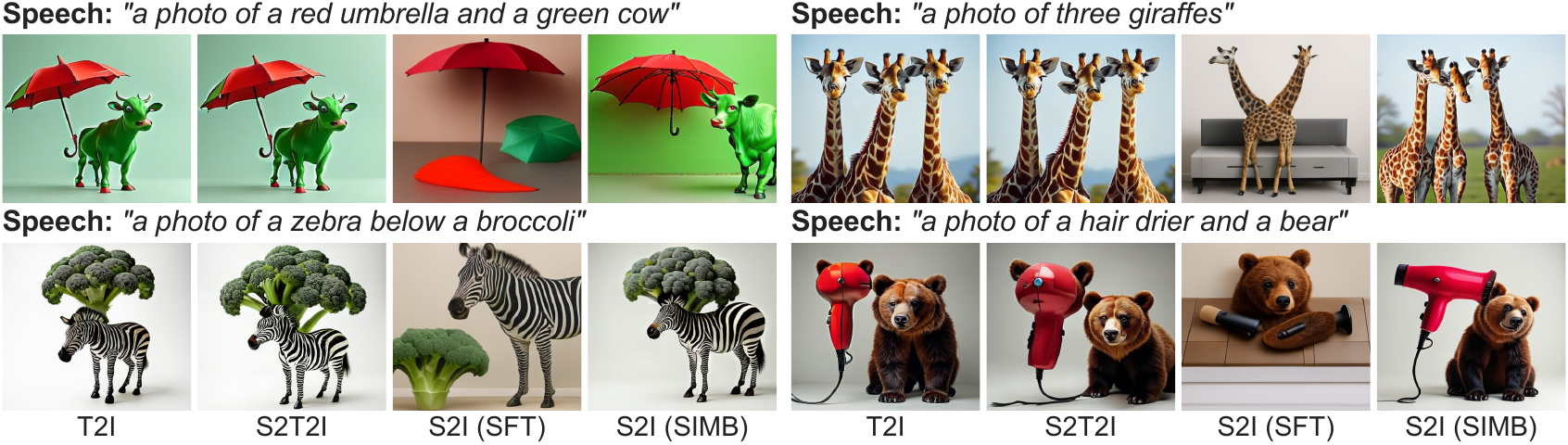}
    \caption{Qualitative comparison on spoken GenEval prompts. From left: T2I with the caption, cascaded inference through the model’s own ASR transcript (S2T2I), and direct S2I with SIMB (SFT) and SIMB (Ours), labeled as SFT and SIMB, respectively. SIMB (Ours) follows the spoken attributes, counts, and layouts that SIMB (SFT) misses.}
    \label{fig:s2i_example}
\end{figure*}

% Single Column
% \begin{figure}[t]
%     \centering
%     \includegraphics[width=1\linewidth]{figs/S2IExample.pdf}
%     \caption{Qualitative comparison on spoken GenEval prompts. From left: text-to-image with the caption (T2I), the same model through its own ASR transcript (S2T2I), direct speech-to-image with baseline, and direct speech-to-image with SIMB. SIMB follows the spoken attributes, counts and layout where the baseline model does not.}
%     \label{fig:s2i_example}
% \end{figure}
\section{Experiments}
\label{sec:experiments}
\begin{table}[t]
\centering
\caption{Comparison of image captioning performance across different pathways.
I, T, and S denote image, text, and speech, respectively.
I2T and I2S generate textual and spoken descriptions directly from images, respectively.
I2T2S first generates a textual description using the model's own I2T capability and then converts it into speech using its T2S capability.
CIDEr is evaluated on COCO and NoCaps, with speech outputs transcribed into text for evaluation.
Higher is better ($\uparrow$).
Bold indicates the best performance among direct I2S pathways.}
\label{tab:image_to_speech}
\footnotesize
\setlength{\tabcolsep}{3.5pt}
\renewcommand{\arraystretch}{1}
\begin{tabular*}{\columnwidth}{@{\extracolsep{\fill}}llcc@{}}
\toprule
Model & Pathway & COCO ($\uparrow$) & NoCaps ($\uparrow$) \\
\midrule
\multirow{3}{*}{AR-Omni}
  & I2T   & 21.99 & 4.30 \\
  & I2T2S & 3.29  & 4.18 \\
  & I2S   & 3.61  & 4.07 \\
\cmidrule(lr){1-4}
\multirow{3}{*}{AnyGPT}
  & I2T   & 99.67 & 32.69 \\
  & I2T2S & 36.23 & 32.10 \\
  & I2S   & 12.33 & 12.83 \\
\cmidrule(lr){1-4}
\multirow{3}{*}{Dynin-Omni}
  & I2T   & 67.58 & 52.80 \\
  & I2T2S & 48.26 & 47.99 \\
  & I2S   & 0.13  & 0.18 \\
\cmidrule(lr){1-4}
\multirow{3}{*}{HyperCLOVAX-8B-Omni}
  & I2T   & 69.80 & 101.86 \\
  & I2T2S & 68.95 & 99.52 \\
  & I2S   & 0.17  & 0.24 \\
\midrule
Janus-Pro-7B
  & I2T   & 54.95 & 54.88 \\
\cmidrule(lr){1-4}
SIMB (SFT)
  & I2S   & 5.53  & 2.53 \\
\cmidrule(lr){1-4}
\multirow{3}{*}{\textbf{SIMB (Ours)}}
  & I2T   & 54.95 & 54.88 \\
  & I2T2S & 38.94 & 34.08 \\
  & I2S   & \textbf{34.58} & \textbf{17.31} \\
\bottomrule
\end{tabular*}
\end{table}
\begin{table}[t]
\centering
\caption{Comparison of image understanding performance across different pathways.
I, T, and S denote image, text, and speech, respectively.
(I+T)2T and (I+S)2T answer image-based questions provided in text and speech, respectively.
For (I+S2T)2T, speech is first transcribed using the model's own S2T capability, and the transcription is used alongside the image to generate a textual answer.
All pathways generate text outputs.
SEED denotes SEED-Bench.
Higher is better ($\uparrow$).
Bold indicates the best performance among direct (I+S)2T pathways.}
\label{tab:image_understanding}
\footnotesize
\setlength{\tabcolsep}{3.5pt}
\renewcommand{\arraystretch}{1}
\resizebox{\columnwidth}{!}{%
\begin{tabular}{llccc}
\toprule
Model & Pathway & GQA ($\uparrow$) & SEED ($\uparrow$) & POPE ($\uparrow$) \\
\midrule
\multirow{3}{*}{AR-Omni}
  & (I+T)2T   & 0.1  & 2.4  & 27.8 \\
  & (I+S2T)2T & 0.0  & 3.9  & 28.5 \\
  & (I+S)2T   & 0.0  & 27.3 & 49.8 \\
\cmidrule(lr){1-5}
\multirow{3}{*}{AnyGPT}
  & (I+T)2T   & 22.8 & 3.4  & 39.4 \\
  & (I+S2T)2T & 15.8 & 0.9  & 32.9 \\
  & (I+S)2T   & 0.0  & 27.3 & 47.3 \\
\cmidrule(lr){1-5}
\multirow{3}{*}{Dynin-Omni}
  & (I+T)2T   & 58.1 & 53.2 & 91.4 \\
  & (I+S2T)2T & 51.3 & 45.3 & 85.1 \\
  & (I+S)2T   & 5.4  & 26.9 & 23.3 \\
\cmidrule(lr){1-5}
\multirow{3}{*}{HyperCLOVAX-8B-Omni}
  & (I+T)2T   & 57.0 & 76.5 & 87.8 \\
  & (I+S2T)2T & 53.8 & 38.6 & 80.2 \\
  & (I+S)2T   & 0.2  & 27.2 & 53.1 \\
\midrule
Janus-Pro-7B
  & (I+T)2T   & 62.0 & 73.8 & 87.4 \\
\cmidrule(lr){1-5}
SIMB (SFT)
  & (I+S)2T   & 43.4 & 38.2 & 50.0 \\
\cmidrule(lr){1-5}
\multirow{3}{*}{\textbf{SIMB (Ours)}}
  & (I+T)2T   & 62.0 & 73.8 & 87.4 \\
  & (I+S2T)2T & 57.1 & 73.3 & 85.2 \\
  & (I+S)2T   & \textbf{45.3} & \textbf{64.9} & \textbf{77.4} \\
\bottomrule
\end{tabular}%
}
\end{table}

\subsection{Experimental Setup}

\paragraph{Implementation details.}
We use Janus-Pro-7B~\cite{chen2025janus} as the vision--language expert.
The speech expert is initialized from Qwen2.5-3B~\cite{qwen2025qwen25technicalreport} and trained on speech--text tasks prior to cross-modal integration.
The newly trained bridges add 1.26B parameters (about 12\% of the frozen experts) and are attached to all 30 layers of the vision--language expert.
Further implementation and training details are provided in Appendix~\ref{app:impl_training}.

\paragraph{Training data.}
For Cross-Modal Self-Distillation, we use image--text--speech triplet datasets such as SpokenCOCO~\cite{hsu-etal-2021-text} and construct additional triplets from image--text datasets such as JourneyDB~\cite{sun2023journeydb} and BLIP3-o~\cite{chen2025blip3} using external TTS models~\cite{du2024cosyvoice,du2025cosyvoice,chen2025f5}.
Details of the datasets and data construction procedure are provided in Appendix~\ref{app:impl_data}.

% For Difficulty-Aware Dynamic Self-Augmentation, we generate augmented prompts to avoid overlap with the evaluation prompts of the corresponding benchmarks.

\paragraph{Compared models.}
We compare SIMB with Omni MLLMs that support image, text, and speech as both inputs and outputs. 
These include autoregressive models AR-Omni~\cite{cheng2026ar}, AnyGPT~\cite{zhan2024anygpt}, and HyperCLOVAX-8B-Omni~\cite{team2026hyperclova}, as well as the diffusion-based Dynin-Omni~\cite{kim2026dynin}.
SIMB (SFT) shares SIMB's architecture, initialization, base training data, and training steps, but is trained with ground-truth cross-entropy without Cross-Modal Self-Distillation or Self-Augmentation.

\paragraph{Benchmarks.}
We evaluate speech--text capabilities using word error rate (WER) on LibriSpeech~\cite{panayotov2015librispeech} test-clean and test-other for ASR, and on VCTK~\cite{yamagishi2019cstr}, SEED-TTS~\cite{anastassiou2024seed} clean, and LibriTTS~\cite{zen2019libritts} for TTS.
For S2I, we use GenEval~\cite{ghosh2023geneval}, T2I-CompBench~\cite{huang2023t2i}, and CLIP-I~\cite{pmlr-v139-radford21a} on COCO.
For I2S, we evaluate transcribed speech using CIDEr~\cite{vedantam2015cider} on COCO and NoCaps~\cite{agrawal2019nocaps}.
For speech-conditioned image understanding, we evaluate textual answers on GQA~\cite{hudson2019gqa}, SEED-Bench~\cite{li2023seed}, and POPE~\cite{li2023evaluating}.

To evaluate S2I and speech-conditioned image understanding, we convert the text prompts of image generation benchmarks and the questions of image understanding benchmarks into speech using external TTS models~\cite{du2024cosyvoice,du2025cosyvoice,chen2025f5}.
Benchmark and protocol details are in Appendix~\ref{app:eval}.

% \paragraph{Evaluation protocol.}
% We evaluate released models using official checkpoints and default settings.
% Cascaded inference combines each model’s own pathways, such as S2T followed by T2I for S2I and I2T followed by T2S for I2S.
% For models that do not officially support I2S, we provide the image with a prompt asking the model to describe it in speech.

% I2S outputs are evaluated by transcribing the generated speech and computing captioning metrics on the transcription, and when a model fails to produce speech, its transcription is treated as empty.

% ------------------------------------------------------------------------------------------
% ------------------------------------------------------------------------------------------
% ------------------------------------------------------------------------------------------

\subsection{Cross-Modal Understanding and Generation}
% We evaluate whether SIMB can generate images from speech, describe images in speech, and answer spoken questions about images.

\paragraph{Speech--text capabilities.}
Table~\ref{tab:asr_tts} presents the S2T and T2S performance of SIMB's speech expert.
SIMB achieves competitive TTS and reasonable ASR performance.
These results indicate that the trained speech expert provides sufficient speech--text capabilities for cross-modal integration.

\paragraph{Speech-to-image generation.}
Table~\ref{tab:image_generation} compares text-to-image generation (T2I), cascaded speech-to-text-to-image generation (S2T2I), and direct speech-to-image generation (S2I).
While existing Omni MLLMs exhibit a large performance gap between S2T2I and direct S2I, SIMB narrows this gap and leads the compared models across all direct S2I metrics.
The gains over SIMB (SFT) demonstrate the effectiveness of combining Cross-Modal Self-Distillation and Self-Augmentation.
MoB keeps the original experts and well-trained pathways unchanged, preserving vision--language and speech--text capabilities throughout training.
% SIMB also performs well on human-recorded speech, as shown in Appendix~\ref{app:exp_robust}.
Qualitative examples are shown in Figure~\ref{fig:s2i_example}.

\paragraph{Image-to-speech generation.}
Table~\ref{tab:image_to_speech} compares image-to-text generation (I2T), cascaded image-to-text-to-speech generation (I2T2S), and direct image-to-speech generation (I2S).
SIMB outperforms the compared models in direct I2S, demonstrating its ability to describe visual content in speech.
MoB enables this capability while preserving vision--language and speech--text capabilities.
Speech quality is further evaluated in Appendix~\ref{app:exp_speechq}.

\paragraph{Speech-conditioned image understanding.}
Table~\ref{tab:image_understanding} evaluates whether SIMB can answer spoken questions about images, comparing (I+T)2T, cascaded (I+S2T)2T, and direct (I+S)2T pathways.
SIMB outperforms the compared models in direct (I+S)2T, demonstrating joint understanding of images and spoken questions.
By avoiding a separate S2T stage, the direct pathway reduces per-question latency on an A100 GPU from 1.85s for the cascaded pathway to 1.00s.

% ------------------------------------------------------------------------------------------
% ------------------------------------------------------------------------------------------
% ------------------------------------------------------------------------------------------
\begin{table}[t]
\centering
\caption{Ablation study of bridge architectures across multimodal tasks.
I, T, and S denote image, text, and speech, respectively.
LS-C denotes LibriSpeech test-clean.
S2T and T2S are evaluated using WER (\%).
Both variants follow the SIMB (SFT) setting with the same initialization, data, and ground-truth cross-entropy supervision, so only the bridge structure differs.}
\label{tab:mob_arch_ablation}
\footnotesize
\setlength{\tabcolsep}{2pt}
\renewcommand{\arraystretch}{1.2}
\begin{tabular*}{\columnwidth}{@{\extracolsep{\fill}}lcccc@{}}
\toprule
\multirow{2}{*}{Architecture}
& LS-C ($\downarrow$)
& VCTK ($\downarrow$)
& GQA ($\uparrow$)
& GenEval ($\uparrow$) \\
& S2T
& T2S
& (I+S)2T
& S2I \\
\midrule
\textbf{SIMB (SFT) w/ MoB}
& \textbf{6.4} & \textbf{3.2} & \textbf{43.4} & \textbf{28.39} \\
\midrule
SIMB (SFT) w/ MoT
& 8.1 & 6.0 & 39.8 & 4.80 \\
\bottomrule
\end{tabular*}
\end{table}
\subsection{Ablation Study}

\paragraph{Preserving capabilities of frozen experts with MoB.}
Table~\ref{tab:mob_arch_ablation} compares MoT and MoB when learning new cross-modal pathways under the same SIMB (SFT) training settings.
Since the experts remain frozen in both variants, preserved capabilities should appear as S2T and T2S retaining their original performance in Table~\ref{tab:asr_tts}.
With MoT, however, these pathways degrade, and new cross-modal pathways such as (I+S)2T and S2I also perform worse.
This indicates that, when all pathways share cross-modal parameters as in MoT, learning new pathways interferes with well-trained ones.
In contrast, MoB handles cross-modal interactions through dedicated bridges, keeping well-trained pathways at their original performance while learning new cross-modal pathways more effectively.
Additional bridge ablations are provided in Appendix~\ref{app:exp_bridge}.

\begin{table}[t]
\centering
\caption{Ablation of Teacher-Output Distillation (TOD), Student-Output Distillation (SOD), and Difficulty-Aware Dynamic Self-Augmentation (Self-Aug.).
SIMB (SFT) trains the bridges with ground-truth cross-entropy on external datasets, and each subsequent row adds the checked components.
I, S, and T denote image, speech, and text, respectively.
S2I, I2S, and (I+S)2T are evaluated using GenEval, CIDEr on COCO, and SEED-Bench, respectively, where higher is better ($\uparrow$).}
\label{tab:self_distillation_augmentation_ablation}
\footnotesize
\setlength{\tabcolsep}{2pt}
\renewcommand{\arraystretch}{1.2}
\begin{tabular*}{\columnwidth}{@{\extracolsep{\fill}}lcccccc@{}}
\toprule
\multirow{2}{*}{Method}
& \multirow{2}{*}{TOD}
& \multirow{2}{*}{SOD}
& Self-
& GenEval ($\uparrow$) & COCO ($\uparrow$) & SEED ($\uparrow$) \\
& & & Aug.
& S2I & I2S & (I+S)2T \\
\midrule
SIMB (SFT) & & & & 28.39 & 5.53 & 38.2 \\
 & \checkmark & & & 40.14 & 7.94 & 55.3 \\
 & \checkmark & \checkmark & & 58.25 & 2.43 & 55.9 \\
\midrule
\textbf{SIMB (Ours)} & \checkmark & \checkmark & \checkmark & \textbf{69.86} & \textbf{34.58} & \textbf{64.9} \\
\bottomrule
\end{tabular*}
\end{table}

\paragraph{Effects of Cross-Modal Self-Distillation and Self-Augmentation.}
Table~\ref{tab:self_distillation_augmentation_ablation} evaluates the effects of TOD, SOD, and Self-Aug.
TOD consistently improves over SIMB (SFT), demonstrating that supervision from well-trained pathways helps transfer existing capabilities to new modality combinations.
SOD further improves S2I by supervising the student in its own generation contexts, although its gains are not consistent across all tasks.
Self-Aug. then improves all evaluated tasks, suggesting that additional samples selected by teacher--student discrepancy effectively complement distillation.
As a result, SIMB (Ours) performs best on all tasks, highlighting the complementary roles of these components.

\section{Conclusion}
\label{sec:conclusion}
We presented SIMB, which extends a pretrained MLLM with new modalities through a Mixture-of-Bridges (MoB) without forgetting.
MoB connects frozen modality experts through learnable bridges, so that new modality combinations are learned by training only the bridges while existing capabilities remain intact.
Cross-Modal Self-Distillation trains these bridges by using the model's well-trained pathways as teachers, extracting more informative supervision from limited paired data.
Difficulty-Aware Dynamic Self-Augmentation further alleviates data scarcity by generating additional samples with these pathways and selecting those with large teacher--student discrepancies.
Experiments show that SIMB preserves existing capabilities, outperforms competing models on data-scarce cross-modal tasks, and performs comparably to cascaded inference, even surpassing it on some metrics.
These findings suggest that pretrained models can be extended to new modality combinations by transferring their existing capabilities through dedicated bridges.

% \clearpage
% \input{sec/X_LLM_usage_statemet}
\section*{Acknowledgment}
\label{sec:Acknowledgment}
The authors thank Prof.~Shinji Watanabe (Carnegie Mellon University) for his guidance and insightful discussions.

This work was supported by the KT (Korea Telecom)-Korea University AICT R\&D Center.
This work was also supported by the National Research Foundation of Korea (NRF) grant funded by the Korea government (MSIT) (No.~RS-2024-00353007, 33\%), and by the Institute of Information \& communications Technology Planning \& Evaluation (IITP) grant funded by the Korea government (MSIT) (No.~RS-2019-II190079, Artificial Intelligence Graduate School Program (Korea University), 34\%) and (No.~RS-2026-25505492, AI Computing Support Project for R\&D, High-Performance Research AI Computing Infrastructure Support at the 2 PFLOPS Scale, 33\%).
{
    \small
    \bibliographystyle{ieeenat_fullname}
    \bibliography{main}

@String(CVPR= {IEEE Conf. Comput. Vis. Pattern Recog.})

@String(ICCV= {Int. Conf. Comput. Vis.})

@String(ICASSP=	{ICASSP})

@String(CVPR  = {CVPR})

@String(ICCV  = {ICCV})

@misc{qwen38,
    title = {{Qwen3.8-Max}: A New Bar for Coding and Cowork},
    url = {https://qwen.ai/blog?id=qwen3.8},
    author = {{Qwen Team}},
    month = {August},
    year = {2026}
}

@article{wang2025internvl3,
  title={Internvl3. 5: Advancing open-source multimodal models in versatility, reasoning, and efficiency},
  author={Wang, Weiyun and Gao, Zhangwei and Gu, Lixin and Pu, Hengjun and Cui, Long and Wei, Xingguang and Liu, Zhaoyang and Jing, Linglin and Ye, Shenglong and Shao, Jie and others},
  journal={arXiv preprint arXiv:2508.18265},
  year={2025}
}

@article{zeng2026glm,
  title={Glm-5: from vibe coding to agentic engineering},
  author={Zeng, Aohan and Lv, Xin and Hou, Zhenyu and Du, Zhengxiao and Zheng, Qinkai and Chen, Bin and Yin, Da and Ge, Chendi and Huang, Chenghua and Xie, Chengxing and others},
  journal={arXiv preprint arXiv:2602.15763},
  year={2026}
}

@article{team2026kimi,
  title={Kimi k3: Open frontier intelligence},
  author={Team, Kimi and Bai, Tongtong and Bai, Yifan and Bao, Yiping and Cai, Jianfeng and Cai, Xinyuan and Cao, Peizhou and Cao, Yuxuan and Chai, Ziwei and Charles, Y and others},
  journal={arXiv preprint arXiv:2607.24653},
  year={2026}
}

@misc{deepseekai2026deepseekv4,
      title={DeepSeek-V4: Towards Highly Efficient Million-Token Context Intelligence},
      author={DeepSeek-AI},
      year={2026},
}

@article{chen2025janus,
  title={Janus-pro: Unified multimodal understanding and generation with data and model scaling},
  author={Chen, Xiaokang and Wu, Zhiyu and Liu, Xingchao and Pan, Zizheng and Liu, Wen and Xie, Zhenda and Yu, Xingkai and Ruan, Chong},
  journal={arXiv preprint arXiv:2501.17811},
  year={2025}
}

@misc{qwen2025qwen25technicalreport,
      title={Qwen2.5 Technical Report}, 
      author={Qwen and An Yang and Baosong Yang and Beichen Zhang and Binyuan Hui and Bo Zheng and Bowen Yu and Chengyuan Li and Dayiheng Liu and Fei Huang and Haoran Wei and Huan Lin and Jian Yang and Jianhong Tu and Jianwei Zhang and Jianxin Yang and Jiaxi Yang and Jingren Zhou and Junyang Lin and Kai Dang and Keming Lu and Keqin Bao and Kexin Yang and Le Yu and Mei Li and Mingfeng Xue and Pei Zhang and Qin Zhu and Rui Men and Runji Lin and Tianhao Li and Tianyi Tang and Tingyu Xia and Xingzhang Ren and Xuancheng Ren and Yang Fan and Yang Su and Yichang Zhang and Yu Wan and Yuqiong Liu and Zeyu Cui and Zhenru Zhang and Zihan Qiu},
      year={2025},
      eprint={2412.15115},
      archivePrefix={arXiv},
      primaryClass={cs.CL},
      url={https://arxiv.org/abs/2412.15115}, 
}

@article{li2025dualcodec,
  title={Dualcodec: A low-frame-rate, semantically-enhanced neural audio codec for speech generation},
  author={Li, Jiaqi and Lin, Xiaolong and Li, Zhekai and Huang, Shixi and Wang, Yuancheng and Wang, Chaoren and Zhan, Zhenpeng and Wu, Zhizheng},
  journal={arXiv preprint arXiv:2505.13000},
  year={2025}
}

@article{tian2025opuslm,
  title={Opuslm: A family of open unified speech language models},
  author={Tian, Jinchuan and Chen, William and Peng, Yifan and Shi, Jiatong and Arora, Siddhant and Bharadwaj, Shikhar and Maekaku, Takashi and Shinohara, Yusuke and Goto, Keita and Yue, Xiang and others},
  journal={arXiv preprint arXiv:2506.17611},
  year={2025}
}

@article{cheng2026ar,
  title={AR-Omni: A Unified Autoregressive Model for Any-to-Any Generation},
  author={Cheng, Dongjie and Yuan, Ruifeng and Li, Yongqi and You, Runyang and Wang, Wenjie and Nie, Liqiang and Zhang, Lei and Li, Wenjie},
  journal={arXiv preprint arXiv:2601.17761},
  year={2026}
}

@article{cui2026minicpm,
  title={Minicpm-o 4.5: Towards real-time full-duplex omni-modal interaction},
  author={Cui, Junbo and Xu, Bokai and Wang, Chongyi and Yu, Tianyu and Sun, Weiyue and Xu, Yingjing and Wang, Tianran and He, Zhihui and Ma, Wenshuo and Cai, Tianchi and others},
  journal={arXiv preprint arXiv:2604.27393},
  year={2026}
}

@article{kim2026dynin,
  title={Dynin-Omni: Omnimodal Unified Large Diffusion Language Model},
  author={Kim, Jaeik and Kim, Woojin and Hong, Jihwan and Lee, Yejoon and Hyeon, Sieun and Lim, Mintaek and Han, Yunseok and Kim, Dogeun and Lee, Hoeun and Kim, Hyunggeun and others},
  journal={arXiv preprint arXiv:2604.00007},
  year={2026}
}

@article{team2026hyperclova,
  title={Hyperclova x 8b omni},
  author={Team, NAVER Cloud HyperCLOVA X},
  journal={arXiv preprint arXiv:2601.01792},
  year={2026}
}

@inproceedings{luo2026next,
  title={Next-omni: Towards any-to-any omnimodal foundation models with discrete flow matching},
  author={Luo, Run and Xia, Xiaobo and Wang, Lu and Chen, Longze and Shan, Renke and Luo, Jing and Yang, Min and Chua, Tat-Seng},
  booktitle={International Conference on Learning Representations},
  volume={2026},
  pages={147298--147334},
  year={2026}
}

@article{team2026qwen3,
  title={Qwen3. 5-omni technical report},
  author={Team, Qwen},
  journal={arXiv preprint arXiv:2604.15804},
  year={2026}
}

@inproceedings{wang2025mio,
  title={Mio: A foundation model on multimodal tokens},
  author={Wang, Zekun Moore and Zhu, King and Xu, Chunpu and Zhou, Wangchunshu and Liu, Jiaheng and Zhang, Yibo and Wang, Jessie and Shi, Ning and Li, Siyu and Li, Yizhi and others},
  booktitle={Proceedings of the 2025 Conference on Empirical Methods in Natural Language Processing},
  pages={5077--5099},
  year={2025}
}

@article{ai2025ming,
  title={Ming-omni: A unified multimodal model for perception and generation},
  author={AI, Inclusion and Gong, Biao and Zou, Cheng and Zheng, Chuanyang and Zhou, Chunluan and Yan, Canxiang and Jin, Chunxiang and Shen, Chunjie and Zheng, Dandan and Wang, Fudong and others},
  journal={arXiv preprint arXiv:2506.09344},
  year={2025}
}

@inproceedings{zhan2024anygpt,
  title={Anygpt: Unified multimodal llm with discrete sequence modeling},
  author={Zhan, Jun and Dai, Junqi and Ye, Jiasheng and Zhou, Yunhua and Zhang, Dong and Liu, Zhigeng and Zhang, Xin and Yuan, Ruibin and Zhang, Ge and Li, Linyang and others},
  booktitle={Proceedings of the 62nd Annual Meeting of the Association for Computational Linguistics (Volume 1: Long Papers)},
  pages={9637--9662},
  year={2024}
}

@inproceedings{zhang2025merge,
  title={Merge then realign: Simple and effective modality-incremental continual learning for multimodal llms},
  author={Zhang, Dingkun and Qi, Shuhan and Xiao, Xinyu and Chen, Kehai and Wang, Xuan},
  booktitle={Proceedings of the 2025 Conference on Empirical Methods in Natural Language Processing},
  pages={13159--13175},
  year={2025}
}

@article{wei2025mitigating,
  title={Mitigating intra-and inter-modal forgetting in continual learning of unified multimodal models},
  author={Wei, Xiwen and Munir, Mustafa and Marculescu, Radu},
  journal={Advances in Neural Information Processing Systems},
  volume={38},
  pages={151991--152019},
  year={2025}
}

@article{yu2024llms,
  title={{LLMs} Can Evolve Continually on Modality for {X}-Modal Reasoning},
  author={Yu, Jiazuo and Xiong, Haomiao and Zhang, Lu and Diao, Haiwen and Zhuge, Yunzhi and Hong, Lanqing and Wang, Dong and Lu, Huchuan and He, You and Chen, Long},
  journal={Advances in Neural Information Processing Systems},
  volume={37},
  pages={49834--49858},
  year={2024}
}

@article{fu2025vita,
  title={VITA-1.5: Towards GPT-4o Level Real-Time Vision and Speech Interaction},
  author={Fu, Chaoyou and Lin, Haojia and Wang, Xiong and zhang, yifan and Shen, Yunhang and Liu, Xiaoyu and Cao, Haoyu and Long, Zuwei and Gao, Heting and Li, Ke and MA, Long and Zheng, Xiawu and Ji, Rongrong and Sun, Xing and Shan, Caifeng and He, Ran},
  journal={Advances in Neural Information Processing Systems},
  volume={38},
  pages={75300--75320},
  year={2025}
}

@article{liang2024mixture,
  title={Mixture-of-transformers: A sparse and scalable architecture for multi-modal foundation models},
  author={Liang, Weixin and Yu, Lili and Luo, Liang and Iyer, Srinivasan and Dong, Ning and Zhou, Chunting and Ghosh, Gargi and Lewis, Mike and Yih, Wen-tau and Zettlemoyer, Luke and others},
  journal={arXiv preprint arXiv:2411.04996},
  year={2024}
}

@article{deng2025emerging,
  title={Emerging properties in unified multimodal pretraining},
  author={Deng, Chaorui and Zhu, Deyao and Li, Kunchang and Gou, Chenhui and Li, Feng and Wang, Zeyu and Zhong, Shu and Yu, Weihao and Nie, Xiaonan and Song, Ziang and others},
  journal={arXiv preprint arXiv:2505.14683},
  year={2025}
}

@article{wang2025growing,
  title={Growing visual generative capacity for pre-trained mllms},
  author={Wang, Hanyu and Han, Jiaming and Yang, Ziyan and Zhao, Qi and Lin, Shanchuan and Yue, Xiangyu and Shrivastava, Abhinav and Yang, Zhenheng and Chen, Hao},
  journal={arXiv preprint arXiv:2510.01546},
  year={2025}
}

@inproceedings{wang2026hbridge,
  title={Hbridge: H-shape bridging of heterogeneous experts for unified multimodal understanding and generation},
  author={Wang, Xiang and Zhang, Zhifei and Zhang, He and Lin, Zhe and Zhou, Yuqian and Liu, Qing and Zhang, Shiwei and Li, Yijun and Liu, Shaoteng and Zheng, Haitian and others},
  booktitle={Proceedings of the IEEE/CVF Conference on Computer Vision and Pattern Recognition},
  pages={14767--14778},
  year={2026}
}

@article{snell2022learning,
  title={Learning by distilling context},
  author={Snell, Charlie and Klein, Dan and Zhong, Ruiqi},
  journal={arXiv preprint arXiv:2209.15189},
  year={2022}
}

@article{shenfeld2026self,
  title={Self-distillation enables continual learning},
  author={Shenfeld, Idan and Damani, Mehul and H{\"u}botter, Jonas and Agrawal, Pulkit},
  journal={arXiv preprint arXiv:2601.19897},
  year={2026}
}

@article{hubotter2026reinforcement,
  title={Reinforcement learning via self-distillation},
  author={H{\"u}botter, Jonas and L{\"u}beck, Frederike and Behric, Lejs and Baumann, Anton and Bagatella, Marco and Marta, Daniel and Hakimi, Ido and Shenfeld, Idan and Buening, Thomas Kleine and Guestrin, Carlos and others},
  journal={arXiv preprint arXiv:2601.20802},
  year={2026}
}

@article{zhao2026self,
  title={Self-distilled reasoner: On-policy self-distillation for large language models},
  author={Zhao, Siyan and Xie, Zhihui and Liu, Mengchen and Huang, Jing and Pang, Guan and Chen, Feiyu and Grover, Aditya},
  journal={arXiv preprint arXiv:2601.18734},
  year={2026}
}

@inproceedings{hu2025investigating,
  title={Investigating and enhancing vision-audio capability in omnimodal large language models},
  author={Hu, Rui and Qiu, Delai and Wei, Shuyu and Zhang, Jiaming and Wang, Yining and Liu, Shengping and Sang, Jitao},
  booktitle={Findings of the Association for Computational Linguistics: ACL 2025},
  pages={7452--7463},
  year={2025}
}

@article{hu2026cord,
  title={Cord: Bridging the audio-text reasoning gap via weighted on-policy cross-modal distillation},
  author={Hu, Jing and Zhu, Danxiang and Luo, Xianlong and Zhang, Dan and He, Shuwei and Lei, Yishu and Zheng, Haitao and Feng, Shikun and He, Jingzhou and Sun, Yu and others},
  journal={arXiv preprint arXiv:2601.16547},
  year={2026}
}

@article{gu2023minillm,
  title={Minillm: On-policy distillation of large language models},
  author={Gu, Yuxian and Dong, Li and Wei, Furu and Huang, Minlie},
  journal={arXiv preprint arXiv:2306.08543},
  year={2023}
}

@misc{agarwal2024onpolicydistillationlanguagemodels,
      title={On-Policy Distillation of Language Models: Learning from Self-Generated Mistakes}, 
      author={Rishabh Agarwal and Nino Vieillard and Yongchao Zhou and Piotr Stanczyk and Sabela Ramos and Matthieu Geist and Olivier Bachem},
      year={2024},
      eprint={2306.13649},
      archivePrefix={arXiv},
      primaryClass={cs.LG},
      url={https://arxiv.org/abs/2306.13649}, 
}

@article{du2024cosyvoice,
  title={Cosyvoice 2: Scalable streaming speech synthesis with large language models},
  author={Du, Zhihao and Wang, Yuxuan and Chen, Qian and Shi, Xian and Lv, Xiang and Zhao, Tianyu and Gao, Zhifu and Yang, Yexin and Gao, Changfeng and Wang, Hui and others},
  journal={arXiv preprint arXiv:2412.10117},
  year={2024}
}

@article{du2025cosyvoice,
  title={Cosyvoice 3: Towards in-the-wild speech generation via scaling-up and post-training},
  author={Du, Zhihao and Gao, Changfeng and Wang, Yuxuan and Yu, Fan and Zhao, Tianyu and Wang, Hao and Lv, Xiang and Wang, Hui and Ni, Chongjia and Shi, Xian and others},
  journal={arXiv preprint arXiv:2505.17589},
  year={2025}
}

@inproceedings{ao2022speecht5,
  title={Speecht5: Unified-modal encoder-decoder pre-training for spoken language processing},
  author={Ao, Junyi and Wang, Rui and Zhou, Long and Wang, Chengyi and Ren, Shuo and Wu, Yu and Liu, Shujie and Ko, Tom and Li, Qing and Zhang, Yu and others},
  booktitle={Proceedings of the 60th annual meeting of the association for computational linguistics (volume 1: Long papers)},
  pages={5723--5738},
  year={2022}
}

@inproceedings{hsu-etal-2021-text,
    title = "Text-Free Image-to-Speech Synthesis Using Learned Segmental Units",
    author = "Hsu, Wei-Ning  and
      Harwath, David  and
      Miller, Tyler  and
      Song, Christopher  and
      Glass, James",
    editor = "Zong, Chengqing  and
      Xia, Fei  and
      Li, Wenjie  and
      Navigli, Roberto",
    booktitle = "Proceedings of the 59th Annual Meeting of the {A}ssociation for {C}omputational {L}inguistics and the 11th International Joint Conference on Natural Language Processing (Volume 1: Long Papers)",
    month = aug,
    year = "2021",
    address = "Online",
    publisher = "Association for Computational Linguistics",
    url = "https://aclanthology.org/2021.acl-long.411/",
    doi = "10.18653/v1/2021.acl-long.411",
    pages = "5284--5300"
}

@article{sun2023journeydb,
  title={Journeydb: A benchmark for generative image understanding},
  author={Sun, Keqiang and Pan, Junting and Ge, Yuying and Li, Hao and Duan, Haodong and Wu, Xiaoshi and Zhang, Renrui and Zhou, Aojun and Qin, Zipeng and Wang, Yi and others},
  journal={Advances in neural information processing systems},
  volume={36},
  pages={49659--49678},
  year={2023}
}

@article{chen2025blip3,
  title={Blip3-o: A family of fully open unified multimodal models-architecture, training and dataset},
  author={Chen, Jiuhai and Xu, Zhiyang and Pan, Xichen and Hu, Yushi and Qin, Can and Goldstein, Tom and Huang, Lifu and Zhou, Tianyi and Xie, Saining and Savarese, Silvio and others},
  journal={arXiv preprint arXiv:2505.09568},
  year={2025}
}

@inproceedings{panayotov2015librispeech,
  title={Librispeech: an asr corpus based on public domain audio books},
  author={Panayotov, Vassil and Chen, Guoguo and Povey, Daniel and Khudanpur, Sanjeev},
  booktitle={2015 IEEE international conference on acoustics, speech and signal processing (ICASSP)},
  pages={5206--5210},
  year={2015},
  organization={IEEE}
}

@misc{yamagishi2019cstr,
  title={Cstr vctk corpus: English multi-speaker corpus for cstr voice cloning toolkit (version 0.92)},
  author={Yamagishi, Junichi and Veaux, Christophe and MacDonald, Kirsten},
  year={2019},
  publisher={University of Edinburgh, The Centre for Speech Technology Research (CSTR)},
  doi={10.7488/ds/2645},
  url={https://doi.org/10.7488/ds/2645},
}

@article{anastassiou2024seed,
  title={Seed-tts: A family of high-quality versatile speech generation models},
  author={Anastassiou, Philip and Chen, Jiawei and Chen, Jitong and Chen, Yuanzhe and Chen, Zhuo and Chen, Ziyi and Cong, Jian and Deng, Lelai and Ding, Chuang and Gao, Lu and others},
  journal={arXiv preprint arXiv:2406.02430},
  year={2024}
}

@article{zen2019libritts,
  title={Libritts: A corpus derived from librispeech for text-to-speech},
  author={Zen, Heiga and Dang, Viet and Clark, Rob and Zhang, Yu and Weiss, Ron J and Jia, Ye and Chen, Zhifeng and Wu, Yonghui},
  journal={arXiv preprint arXiv:1904.02882},
  year={2019}
}

@article{ghosh2023geneval,
  title={Geneval: An object-focused framework for evaluating text-to-image alignment},
  author={Ghosh, Dhruba and Hajishirzi, Hannaneh and Schmidt, Ludwig},
  journal={Advances in Neural Information Processing Systems},
  volume={36},
  pages={52132--52152},
  year={2023}
}

@article{huang2023t2i,
  title={T2i-compbench: A comprehensive benchmark for open-world compositional text-to-image generation},
  author={Huang, Kaiyi and Sun, Kaiyue and Xie, Enze and Li, Zhenguo and Liu, Xihui},
  journal={Advances in Neural Information Processing Systems},
  volume={36},
  pages={78723--78747},
  year={2023}
}

@InProceedings{pmlr-v139-radford21a,
  title = 	 {Learning Transferable Visual Models From Natural Language Supervision},
  author =       {Radford, Alec and Kim, Jong Wook and Hallacy, Chris and Ramesh, Aditya and Goh, Gabriel and Agarwal, Sandhini and Sastry, Girish and Askell, Amanda and Mishkin, Pamela and Clark, Jack and Krueger, Gretchen and Sutskever, Ilya},
  booktitle = 	 {Proceedings of the 38th International Conference on Machine Learning},
  pages = 	 {8748--8763},
  year = 	 {2021},
  editor = 	 {Meila, Marina and Zhang, Tong},
  volume = 	 {139},
  series = 	 {Proceedings of Machine Learning Research},
  month = 	 {18--24 Jul},
  publisher =    {PMLR},
  url = 	 {https://proceedings.mlr.press/v139/radford21a.html}
}

@inproceedings{lin2014microsoft,
  title={Microsoft coco: Common objects in context},
  author={Lin, Tsung-Yi and Maire, Michael and Belongie, Serge and Hays, James and Perona, Pietro and Ramanan, Deva and Doll{\'a}r, Piotr and Zitnick, C Lawrence},
  booktitle={European conference on computer vision},
  pages={740--755},
  year={2014},
  organization={Springer}
}

@inproceedings{vedantam2015cider,
  title={Cider: Consensus-based image description evaluation},
  author={Vedantam, Ramakrishna and Lawrence Zitnick, C and Parikh, Devi},
  booktitle={Proceedings of the IEEE conference on computer vision and pattern recognition},
  pages={4566--4575},
  year={2015}
}

@inproceedings{agrawal2019nocaps,
  title={Nocaps: Novel object captioning at scale},
  author={Agrawal, Harsh and Desai, Karan and Wang, Yufei and Chen, Xinlei and Jain, Rishabh and Johnson, Mark and Batra, Dhruv and Parikh, Devi and Lee, Stefan and Anderson, Peter},
  booktitle={2019 IEEE/CVF International Conference on Computer Vision (ICCV)},
  pages={8947--8956},
  year={2019},
  organization={IEEE}
}

@inproceedings{hudson2019gqa,
  title={Gqa: A new dataset for real-world visual reasoning and compositional question answering},
  author={Hudson, Drew A and Manning, Christopher D},
  booktitle={2019 IEEE/CVF Conference on Computer Vision and Pattern Recognition (CVPR)},
  pages={6693--6702},
  year={2019},
  organization={IEEE}
}

@article{li2023seed,
  title={Seed-bench: Benchmarking multimodal llms with generative comprehension},
  author={Li, Bohao and Wang, Rui and Wang, Guangzhi and Ge, Yuying and Ge, Yixiao and Shan, Ying},
  journal={arXiv preprint arXiv:2307.16125},
  year={2023}
}

@inproceedings{li2023evaluating,
  title={Evaluating object hallucination in large vision-language models},
  author={Li, Yifan and Du, Yifan and Zhou, Kun and Wang, Jinpeng and Zhao, Xin and Wen, Ji-Rong},
  booktitle={Proceedings of the 2023 conference on empirical methods in natural language processing},
  pages={292--305},
  year={2023}
}

@article{pratap2020mls,
  title={Mls: A large-scale multilingual dataset for speech research},
  author={Pratap, Vineel and Xu, Qiantong and Sriram, Anuroop and Synnaeve, Gabriel and Collobert, Ronan},
  journal={arXiv preprint arXiv:2012.03411},
  year={2020}
}

@article{chen2021gigaspeech,
  title={Gigaspeech: An evolving, multi-domain asr corpus with 10,000 hours of transcribed audio},
  author={Chen, Guoguo and Chai, Shuzhou and Wang, Guanbo and Du, Jiayu and Zhang, Wei-Qiang and Weng, Chao and Su, Dan and Povey, Daniel and Trmal, Jan and Zhang, Junbo and others},
  journal={arXiv preprint arXiv:2106.06909},
  year={2021}
}

@inproceedings{ardila2020common,
  title={Common voice: A massively-multilingual speech corpus},
  author={Ardila, Rosana and Branson, Megan and Davis, Kelly and Kohler, Michael and Meyer, Josh and Henretty, Michael and Morais, Reuben and Saunders, Lindsay and Tyers, Francis and Weber, Gregor},
  booktitle={Proceedings of the twelfth language resources and evaluation conference},
  pages={4218--4222},
  year={2020}
}

@inproceedings{sharma2018conceptual,
  title={Conceptual captions: A cleaned, hypernymed, image alt-text dataset for automatic image captioning},
  author={Sharma, Piyush and Ding, Nan and Goodman, Sebastian and Soricut, Radu},
  booktitle={Proceedings of the 56th Annual Meeting of the Association for Computational Linguistics (Volume 1: Long Papers)},
  pages={2556--2565},
  year={2018}
}

@article{havard2017speech,
  title={Speech-coco: 600k visually grounded spoken captions aligned to mscoco data set},
  author={Havard, William and Besacier, Laurent and Rosec, Olivier},
  journal={arXiv preprint arXiv:1707.08435},
  year={2017}
}

@inproceedings{oh2026ospo,
  title={OSPO: Object-Centric Self-Improving Preference Optimization for Text-to-Image Generation},
  author={Oh, Yoonjin and Kim, Yongjin and Kim, Hyomin and Chi, Donghwan and Kim, Sungwoong},
  booktitle={Proceedings of the IEEE/CVF Conference on Computer Vision and Pattern Recognition},
  pages={7620--7631},
  year={2026}
}

@inproceedings{chen2025f5,
  title={F5-tts: A fairytaler that fakes fluent and faithful speech with flow matching},
  author={Chen, Yushen and Niu, Zhikang and Ma, Ziyang and Deng, Keqi and Wang, Chunhui and JianZhao, JianZhao and Yu, Kai and Chen, Xie},
  booktitle={Proceedings of the 63rd Annual Meeting of the Association for Computational Linguistics (Volume 1: Long Papers)},
  pages={6255--6271},
  year={2025}
}

@inproceedings{karpathy2015deep,
  title={Deep visual-semantic alignments for generating image descriptions},
  author={Karpathy, Andrej and Fei-Fei, Li},
  booktitle={Proceedings of the IEEE conference on computer vision and pattern recognition},
  pages={3128--3137},
  year={2015}
}

@inproceedings{zhu2016visual7w,
  title={Visual7w: Grounded question answering in images},
  author={Zhu, Yuke and Groth, Oliver and Bernstein, Michael and Fei-Fei, Li},
  booktitle={Proceedings of the IEEE conference on computer vision and pattern recognition},
  pages={4995--5004},
  year={2016}
}

@inproceedings{schwenk2022okvqa,
  title={A-okvqa: A benchmark for visual question answering using world knowledge},
  author={Schwenk, Dustin and Khandelwal, Apoorv and Clark, Christopher and Marino, Kenneth and Mottaghi, Roozbeh},
  booktitle={European conference on computer vision},
  pages={146--162},
  year={2022},
  organization={Springer}
}

@article{young-etal-2014-image,
    title = "From image descriptions to visual denotations: New similarity metrics for semantic inference over event descriptions",
    author = "Young, Peter  and
      Lai, Alice  and
      Hodosh, Micah  and
      Hockenmaier, Julia",
    editor = "Lin, Dekang  and
      Collins, Michael  and
      Lee, Lillian",
    journal = "Transactions of the Association for Computational Linguistics",
    volume = "2",
    year = "2014",
    address = "Cambridge, MA",
    publisher = "MIT Press",
    url = "https://aclanthology.org/Q14-1006/",
    doi = "10.1162/tacl_a_00166",
    pages = "67--78"
}

@misc{schuhmann2022laioncoco,
  author       = {Schuhmann, Christoph and K{\"o}pf, Andreas and Coombes, Theo and Vencu, Richard and Trom, Benjamin and Beaumont, Romain},
  title        = {Laion coco: 600M synthetic captions from Laion2B-en},
  year         = {2022},
  month        = {sep},
  howpublished = {\url{https://laion.ai/blog/laion-coco/}},
  note         = {LAION Blog}
}

@article{tong2024cambrian,
  title={Cambrian-1: A fully open, vision-centric exploration of multimodal llms},
  author={Tong, Shengbang and Brown, Ellis and Wu, Penghao and Woo, Sanghyun and Middepogu, Manoj and Akula, Sai C and Yang, Jihan and Yang, Shusheng and Iyer, Adithya and Pan, Xichen and others},
  journal={Advances in Neural Information Processing Systems},
  volume={37},
  pages={87310--87356},
  year={2024}
}

@inproceedings{cheng2022masked,
  title={Masked-attention mask transformer for universal image segmentation},
  author={Cheng, Bowen and Misra, Ishan and Schwing, Alexander G and Kirillov, Alexander and Girdhar, Rohit},
  booktitle={2022 IEEE/CVF Conference on Computer Vision and Pattern Recognition (CVPR)},
  pages={1280--1289},
  year={2022},
  organization={IEEE}
}

@inproceedings{radford2023robust,
  title={Robust speech recognition via large-scale weak supervision},
  author={Radford, Alec and Kim, Jong Wook and Xu, Tao and Brockman, Greg and McLeavey, Christine and Sutskever, Ilya},
  booktitle={International conference on machine learning},
  pages={28492--28518},
  year={2023},
  organization={PMLR}
}

@article{yu2023mm,
  title={Mm-vet: Evaluating large multimodal models for integrated capabilities},
  author={Yu, Weihao and Yang, Zhengyuan and Li, Linjie and Wang, Jianfeng and Lin, Kevin and Liu, Zicheng and Wang, Xinchao and Wang, Lijuan},
  journal={arXiv preprint arXiv:2308.02490},
  year={2023}
}

@article{saeki2022utmos,
  title={Utmos: Utokyo-sarulab system for voicemos challenge 2022},
  author={Saeki, Takaaki and Xin, Detai and Nakata, Wataru and Koriyama, Tomoki and Takamichi, Shinnosuke and Saruwatari, Hiroshi},
  journal={arXiv preprint arXiv:2204.02152},
  year={2022}
}
}

\clearpage
\maketitlesupplementary
\appendix

\section{Implementation Details}
\label{app:impl}

\subsection{MoB Architecture and Parameters}
\label{app:impl_bridge}
In MoB (Section~\ref{sec:mob}), the bridge mappings $B^K_{a\rightarrow b}$ and $B^V_{a\rightarrow b}$ in Eq.~\eqref{eq:bridge_kv} project the hidden states $H_a$ of the input expert into the key and value spaces of the output expert.
Each mapping consists of a pretrained linear projection, $W^K_{a\rightarrow b}$ or $W^V_{a\rightarrow b}$, and a trainable two-layer MLP on its output:
\begin{equation}
\begin{aligned}
K_{a\rightarrow b} &= B^K_{a\rightarrow b}(H_a) \\
    &= W^K_{a\rightarrow b} H_a + \mathrm{MLP}^K_{a\rightarrow b}(W^K_{a\rightarrow b} H_a), \\
V_{a\rightarrow b} &= B^V_{a\rightarrow b}(H_a) \\
    &= W^V_{a\rightarrow b} H_a + \mathrm{MLP}^V_{a\rightarrow b}(W^V_{a\rightarrow b} H_a).
\end{aligned}
\end{equation}
The linear projections are kept frozen and only the MLPs are trained.
% The last layer of each MLP is initialized to zero, so each bridge starts from its linear projection.

In SIMB, bridges are attached to all 30 Transformer layers of the vision--language (VL) expert.
The speech expert uses the first 30 of its 36 layers, and the $i$-th layer of the VL expert is paired with the $i$-th layer of the speech expert.
Table~\ref{tab:app_bridge_params} lists the bridges of MoB in SIMB.
% In the (I+S)2T pathway, the spoken question attends to the image through a VL-to-speech bridge, and the VL expert attends to the spoken question through the speech-to-VL bridge to generate the text answer.
% Pathways without speech input (\eg, T2I and (I+T)2T) run the original VL expert without any bridge.
The VL expert remains identical to Janus-Pro-7B~\cite{chen2025janus}, from which it is initialized, so pathways without speech input, such as T2I and (I+T)2T, produce exactly the same outputs as Janus-Pro-7B.

\begin{table}[t]
\centering\footnotesize
\setlength{\tabcolsep}{4pt}
\caption{Mixture-of-Bridges of SIMB. MLP dimensions (input $\rightarrow$ hidden $\rightarrow$ output) are per layer, for the key and the value each. Parameters are summed over all 30 layers.}
\label{tab:app_bridge_params}
\begin{tabular}{lcr}
\toprule
Bridge (pathway) & MLP dimensions & Trainable parameters \\
\midrule
Speech$\rightarrow$VL (S2I) & $4096 {\rightarrow} 2048 {\rightarrow} 4096$ & 1.01B \\
VL$\rightarrow$speech (I2S) & $256 {\rightarrow} 4096 {\rightarrow} 256$ & 126M \\
VL$\rightarrow$speech ((I+S)2T) & $256 {\rightarrow} 4096 {\rightarrow} 256$ & 126M \\
\midrule
Total & & 1.26B \\
\bottomrule
\end{tabular}
\end{table}

\subsection{Training Details}
\label{app:impl_training}
\paragraph{Speech expert.}
% The speech expert is initialized from Qwen2.5-3B~\cite{qwen2025qwen25technicalreport} and uses its first 30 of 36 layers.
Speech is represented by DualCodec~\cite{li2025dualcodec} tokens with one semantic and seven acoustic codebooks, and we adopt a delay-interleaved architecture similar to OpusLM~\cite{tian2025opuslm}, in which the eight codebooks are offset by one frame each and predicted in parallel.
Before cross-modal integration, the speech expert is trained on S2T and T2S with the VL expert frozen. The input sequence (speech in S2T, text in T2S) is encoded with bidirectional attention, and the output sequence is generated with causal attention.
Table~\ref{tab:app_speech_pt} lists the training data and hyperparameters.

\begin{table}[t]
\centering\footnotesize
\setlength{\tabcolsep}{4pt}
\caption{Speech--text pretraining of the speech expert: hyperparameters (top) and training data with their sampling ratios (bottom).}
\label{tab:app_speech_pt}
\begin{tabular}{ll}
\toprule
Hyperparameter & Value \\
\midrule
Initialization & Qwen2.5-3B (first 30 of 36 layers) \\
Speech tokenizer & DualCodec, 12.5\,Hz~\cite{li2025dualcodec} \\
Codebooks & 1 semantic (16,384) + 7 acoustic (4,096 each) \\
Codebook interleaving & delay pattern~\cite{tian2025opuslm} \\
Max.\ speech length & 240 frames (19.2\,s) \\
Tasks & S2T 30\%, T2S 70\% \\
% Trainable & speech expert \\
Optimizer & AdamW, weight decay 0.05 \\
Learning rate & $2{\times}10^{-4}$, constant, 2\% warm-up \\
Effective batch size & 768 (8 H100 GPUs) \\
Training steps & 60K \\
\bottomrule
\end{tabular}

\vspace{4pt}
\begin{tabular}{lrr}
\toprule
Data & Size & Ratio (\%) \\
\midrule
MLS (English)~\cite{pratap2020mls} & 11.6M & 44.3 \\
GigaSpeech~\cite{chen2021gigaspeech} & 8.31M & 31.0 \\
LibriSpeech~\cite{panayotov2015librispeech} & 281K & 8.9 \\
CommonVoice (English)~\cite{ardila2020common} & 1.10M & 4.4 \\
LibriTTS~\cite{zen2019libritts} & 355K & 4.4 \\
SpokenCOCO~\cite{hsu-etal-2021-text} & 567K & 2.5 \\
CC3M captions~\cite{sharma2018conceptual} (synthesized) & 500K & 2.2 \\
SpeechCOCO~\cite{havard2017speech} & 414K & 1.8 \\
GenEval-style prompts~\cite{ghosh2023geneval} (synthesized) & 58K & 0.3 \\
COCO~\cite{lin2014microsoft} caption templates (synthesized) & 47K & 0.2 \\
\bottomrule
\end{tabular}
\end{table}

\paragraph{Cross-Modal Self-Distillation training.}
Cross-Modal Self-Distillation training connects the two experts through MoB and updates only its bridges.
Both experts stay frozen.
Table~\ref{tab:app_xmodal} lists the hyperparameters. SIMB (SFT) uses the same optimizer settings with ground-truth cross-entropy.

\begin{table}[t]
\centering\footnotesize
\setlength{\tabcolsep}{4pt}
\caption{Hyperparameters of Cross-Modal Self-Distillation training. $a \rightarrow b$ denotes the values before and after Student-Output Distillation is enabled.}
\label{tab:app_xmodal}
\begin{tabular}{@{}ll@{}}
\toprule
Hyperparameter & Value \\
\midrule
% Trainable & MoB bridges (1.26B) \\
% Frozen & VL expert, speech expert \\
Optimizer & AdamW, weight decay 0.05 \\
Precision & bfloat16 \\
Learning rate & $10^{-4} \rightarrow 5{\times}10^{-5}$ \\
Warm-up & 240 steps \\
Effective batch size & 64 $\rightarrow$ 32 (16 H100 GPUs) \\
$\alpha$ in Eq.~\eqref{eq:combined_distillation} & 0 $\rightarrow$ 2/3 \\
Student sampling & temperature 1.0, CFG scale 5 \\
\bottomrule
\end{tabular}
\end{table}

For S2I, we adopt the teacher densification of OSPO~\cite{oh2026ospo}. The T2I teacher is conditioned on a densified version of the prompt, which describes the same content with additional visual detail. The student receives the original prompt as speech. 
% Table~\ref{tab:app_densify} shows the instruction and examples.

% \input{figtabs_appendix/tab_app_densify}

\subsection{Training Data Construction}
\label{app:impl_data}
Table~\ref{tab:app_data} lists the training data of Cross-Modal Self-Distillation, $\mathcal{D}_{\mathrm{train}}$.
S2I/I2S data consist of image--text--speech triplets, and (I+S)2T data consist of an image, a spoken question, and a text answer.
Speech for text-only sources is synthesized with CosyVoice2/3~\cite{du2024cosyvoice,du2025cosyvoice} and F5-TTS~\cite{chen2025f5} from a pool of 153 reference voices.
SpokenCOCO uses its human recordings.
Sources are mixed by fixed sampling weights. Table~\ref{tab:app_data} gives the size and the sampling ratio of each source. One epoch draws 1.40M samples, and training covers about 2.8 epochs.
Evaluation images (COCO Karpathy test~\cite{karpathy2015deep}) and evaluation prompts are excluded from the training data, and augmented prompts are generated so as not to reproduce the evaluation prompts of the corresponding benchmarks.

As Student-Output Distillation proceeds, the (I+S)2T mix is extended with Visual7W~\cite{zhu2016visual7w} and A-OKVQA~\cite{schwenk2022okvqa} questions, GQA questions with text options, and balanced yes/no question pairs on COCO, CC3M, and LAION images. The I2S mix is extended with Flickr30k~\cite{young-etal-2014-image}, LAION-COCO~\cite{schuhmann2022laioncoco}, and CC3M captions. The self-augmented data are described in Appendix~\ref{app:impl_dadsa}.

\begin{table}[t]
\centering\footnotesize
\setlength{\tabcolsep}{4pt}
\caption{Training data of Cross-Modal Self-Distillation ($\mathcal{D}_{\mathrm{train}}$) with their sampling ratios.}
\label{tab:app_data}
\begin{tabular}{lrr}
\toprule
Data & Size & Ratio (\%) \\
\midrule
\multicolumn{3}{l}{\emph{S2I / I2S (image--text--speech triplets)}} \\
SpokenCOCO (human speech) & 567K & 35.6 \\
JourneyDB~\cite{sun2023journeydb} & 560K & 14.2 \\
BLIP3-o~\cite{chen2025blip3} (natural prompts) & 46K & 5.7 \\
BLIP3-o (GenEval-style prompts) & 14K & 3.6 \\
T2I-CompBench~\cite{huang2023t2i} train split & 11K & 3.6 \\
OSPO prompts & 27K & 3.6 \\
\cmidrule(lr){1-3}
Subtotal & 1.23M & 66.2 \\
\midrule
\multicolumn{3}{l}{\emph{(I+S)2T (image, spoken question, text answer)}} \\
Cambrian-7M~\cite{tong2024cambrian} (open-ended) & 487K & 11.6 \\
Cambrian-7M (short-answer subsets) & 633K & 15.0 \\
GQA~\cite{hudson2019gqa} train & 300K & 7.1 \\
\cmidrule(lr){1-3}
Subtotal & 1.42M & 33.8 \\
\midrule
Total & 2.65M & 100.0 \\
\bottomrule
\end{tabular}
\end{table}

\subsection{Difficulty-Aware Dynamic Self-Augmentation}
\label{app:impl_dadsa}
\paragraph{Constructing candidate data.}
In SIMB, the model rewrites prompts sampled from $\mathcal{D}_{\mathrm{train}}$ into new prompts, and synthesizes the corresponding images with its T2I pathway at a classifier-free guidance (CFG) scale of 5, and speech with its T2S pathway.
We refer to each set of candidates as a pool. For example, the color/shape pool contains 28,574 candidates and the texture pool 16,300 candidates.
\paragraph{Selecting candidates by teacher--student discrepancy.} Each candidate is scored by the forward KL in Eq.~\eqref{eq:selection_score} with the current student, using the stored teacher image tokens as prefixes.
We drop the top 1.5\% of scores as outliers (typically caused by imperfect synthesized inputs) and sample the $M$ candidates of Eq.~\eqref{eq:augmentation_buffer} from the top 40\% of the remaining scores, with a fixed quota per prompt category.
\paragraph{Dynamic data updates.} The buffer is refreshed every few thousand training steps. At each refresh, the pools are re-scored with the latest student and the buffer is resampled.
% New pools (\eg, color/shape and texture) are added in later refreshes.
Between two refreshes, the buffer is mixed with $\mathcal{D}_{\mathrm{train}}$ at a fixed ratio.
At the end of training, self-augmented samples make up about 49\% of the training samples.

\subsection{Computational Cost}
\label{app:impl_cost}
\paragraph{Parameters.} MoB adds 1.26B trainable parameters (the MLPs), which is the number reported in Section~\ref{sec:experiments}.
\paragraph{FLOPs.} Bridges are applied once to the speech prompt, and the resulting keys and values are cached.
For a 240-token speech prompt, the S2I bridges cost about 0.72\,TFLOPs (3.0\,GFLOPs per speech token over the 30 layers), and attending to the additional speech keys and values while generating the 576 image tokens adds about 0.14\,TFLOPs.
Generating the image tokens with the 7B VL expert under classifier-free guidance costs about 16.1\,TFLOPs, so MoB adds about 5\% to S2I generation.
The bridges used in I2S and (I+S)2T are about eight times smaller (Table~\ref{tab:app_bridge_params}), so their cost is lower than that of the S2I bridges.
\paragraph{Training cost.} With the settings in Table~\ref{tab:app_xmodal}, a training step takes about 2.5\,s on 16 H100 GPUs with Teacher-Output Distillation only, and about 3.6\,s once Student-Output Distillation, which samples the student-generated sequences during training, is enabled.
\paragraph{Latency.} On a single A100 (batch 1), answering a spoken question with the direct (I+S)2T pathway takes 1.00\,s, compared with 1.85\,s for the cascaded (I+S2T)2T pathway (1.9$\times$).
For S2I, image generation dominates. Direct S2I takes 38.2\,s per prompt, while S2T2I spends 0.44\,s on transcription and 38.0\,s on T2I.

\section{Evaluation Details}
\label{app:eval}

\subsection{Benchmarks and Spoken Prompts}
\label{app:eval_bench}
Spoken prompts and questions are synthesized with the same TTS systems and voice pool as the training data. Robustness to other voices, noise, and human speech is analyzed in Appendix~\ref{app:exp_robust}.
\begin{itemize}
\item \textbf{S2I.}
  \begin{itemize}
  \item GenEval~\cite{ghosh2023geneval}: 553 prompts, 4 seeds (one image per prompt per seed), official Mask2Former~\cite{cheng2022masked} evaluator, mean over the six categories.
  \item T2I-CompBench~\cite{huang2023t2i}: validation split of the six categories (300 prompts each), official toolkit.
  \item COCO~\cite{lin2014microsoft} CLIP-I: CLIP~\cite{pmlr-v139-radford21a} image similarity between the generated and the reference image on 300 Karpathy-test~\cite{karpathy2015deep} images.
  \end{itemize}
\item \textbf{I2S.} Generated speech is transcribed with Whisper-large-v2~\cite{radford2023robust} and scored with CIDEr~\cite{vedantam2015cider}.
  \begin{itemize}
  \item COCO Karpathy test: 5,000 images.
  \item NoCaps~\cite{agrawal2019nocaps} validation: 4,500 images.
  \end{itemize}
\item \textbf{(I+S)2T.}
  \begin{itemize}
  \item GQA~\cite{hudson2019gqa}: 2,000 questions.
  \item SEED-Bench~\cite{li2023seed}: 1,875 image questions. The question is spoken and the options are given as text.
  \item POPE~\cite{li2023evaluating}: 999 questions.
  \end{itemize}
\item \textbf{(I+S)2S.} Spoken answers are transcribed with Whisper-large-v2 before scoring (Appendix~\ref{app:exp_is2s}).
  \begin{itemize}
  \item SEED-Bench: free-form answers.
  \item MM-Vet~\cite{yu2023mm}: 218 questions over six capabilities.
  \end{itemize}
\item \textbf{S2T.}
  \begin{itemize}
  \item LibriSpeech~\cite{panayotov2015librispeech}: test-clean and test-other.
  \end{itemize}
\item \textbf{T2S.} Generated speech is transcribed with Whisper-large-v2.
  \begin{itemize}
  \item VCTK~\cite{yamagishi2019cstr}: 60 speakers $\times$ 10 sentences.
  \item SEED-TTS~\cite{anastassiou2024seed}: the utterances of test-en that do not overlap with our training data, denoted as SEED-TTS clean.
  \item LibriTTS~\cite{zen2019libritts}: 200 sentences from test-clean.
  \end{itemize}
\end{itemize}

\subsection{Metrics and Protocols}
\label{app:eval_protocol}
For SIMB, S2I images are sampled with CFG scale 3, temperature 0.8, and top-$k$ 30. Text answers are decoded greedily, and speech is sampled with temperature 0.8.
Compared models are evaluated with their official checkpoints and default settings.
GQA and POPE answers are compared with the ground truth after lower-casing and removing punctuation. For SEED-Bench, the generated answer is mapped to an option by its letter or, for free-form answers, by the highest token-level F1 with the option texts.

\section{Additional Experiments}
\label{app:exp}

\subsection{MoB Architecture}
\label{app:exp_bridge}
\paragraph{MoT baseline.}
In the MoT~\cite{liang2024mixture} variant of Table~\ref{tab:mob_arch_ablation}, all pathways share a single pair of bridges between the two experts instead of the pathway-specific bridges of MoB.
For a fair comparison, the shared bridges have the same number of trainable parameters as MoB (1.26B).
The MoT variant is trained with ground-truth cross-entropy on the same data as SIMB (SFT). Speech--text data are additionally replayed in 20\% of the batches, since these pathways also pass through the shared bridges.
Because the shared bridges are updated to learn the new pathways, S2T and T2S change even though both experts are frozen, which explains their degradation in Table~\ref{tab:mob_arch_ablation}.

\paragraph{MoB variants.}
Extending Table~\ref{tab:mob_arch_ablation} (MoB vs.\ MoT), we vary the bridges of MoB with a shorter schedule, training each variant with Teacher-Output Distillation for 1/2 epoch (Table~\ref{tab:app_bridge_abl}).
Removing the trainable MLP, reducing its hidden size, or attaching the S2I bridges to only half of the layers substantially slows down S2I learning.
The ablated variants achieve GenEval scores ranging from 0.50 to 7.57, compared to 14.25 for MoB, with the variant using only the lower 15 layers performing worst.
(I+S)2T varies less across variants.
% T2S does not pass through the new bridges in any variant, so the differences in VCTK WER only reflect the sampling of speech tokens.
\begin{table}[t]
\centering\footnotesize
\setlength{\tabcolsep}{3pt}
\caption{MoB variants trained with Teacher-Output Distillation for 1/2 epoch. GenEval: mean of 4 seeds.}
\label{tab:app_bridge_abl}
\resizebox{\linewidth}{!}{%
\begin{tabular}{lccc}
\toprule
& GenEval (\(\uparrow\)) & COCO CLIP-I (\(\uparrow\)) & GQA (\(\uparrow\)) \\
Variant & S2I & S2I & (I+S)2T \\
\midrule
MoB & \textbf{14.25} & \textbf{0.590} & 38.35 \\
Linear layer instead of MLP & 7.57 & 0.557 & 41.0 \\
Narrow MLP (1/4 hidden size) & 3.64 & 0.530 & 39.9 \\
S2I bridges in lower 15 layers & 0.50 & 0.496 & 35.95 \\
S2I bridges in upper 15 layers & 4.60 & 0.561 & 39.3 \\
\bottomrule
\end{tabular}}
\end{table}

\subsection{Forward vs.\ Reverse KL in Student-Output Distillation}
\label{app:exp_kl}
Starting from the Teacher-Output Distillation checkpoint, we train 1,000 steps of Student-Output Distillation on $\mathcal{D}_{\mathrm{train}}$ with either divergence.
All other settings are identical (Table~\ref{tab:app_kl}).
\begin{table}[t]
\centering\footnotesize
\setlength{\tabcolsep}{3pt}
\caption{Divergence in Student-Output Distillation (1K steps from TOD). GenEval: mean of 4 seeds.}
\label{tab:app_kl}
\resizebox{\linewidth}{!}{%
\begin{tabular}{lcccc}
\toprule
& GenEval (\(\uparrow\)) & COCO CLIP-I (\(\uparrow\)) & T2I-CompBench (\(\uparrow\)) & SEED-Bench (\(\uparrow\)) \\
& S2I & S2I & S2I & (I+S)2T \\
\midrule
TOD (start) & 40.14 & 0.653 & 0.175 & 55.3 \\
Forward KL & 44.31 & 0.648 & \textbf{0.224} & \textbf{56.1} \\
Reverse KL (Ours) & \textbf{49.18} & \textbf{0.678} & 0.216 & 56.0 \\
\bottomrule
\end{tabular}}
\end{table}

Reverse KL improves GenEval~\cite{ghosh2023geneval} by 4.87 points over forward KL, with the largest gains on two-object (+13.1) and color attribution (+8.8), and improves COCO~\cite{lin2014microsoft} CLIP-I~\cite{pmlr-v139-radford21a} from 0.648 to 0.678, while T2I-CompBench~\cite{huang2023t2i} is comparable.
Although forward KL is slightly higher on texture, reverse KL is better overall, so SIMB uses reverse KL.

\subsection{Token Weighting in Student-Output Distillation}
\label{app:exp_tokw}
We also weight the per-token reverse KL by the student error (the KL divergence between the student and teacher distributions at that token) or by the teacher's sensitivity to the prompt (the JS divergence between the teacher distributions with and without the caption). Table~\ref{tab:app_tokw} compares them with uniform weights.
\begin{table}[t]
\centering\footnotesize
\setlength{\tabcolsep}{3pt}
\caption{Token weighting on top of reverse KL (1K steps from TOD).}
\label{tab:app_tokw}
\resizebox{\linewidth}{!}{%
\begin{tabular}{lcccc}
\toprule
& GenEval (\(\uparrow\)) & COCO CLIP-I (\(\uparrow\)) & T2I-CompBench (\(\uparrow\)) & SEED-Bench (\(\uparrow\)) \\
& S2I & S2I & S2I & (I+S)2T \\
\midrule
Uniform (Ours) & 49.18 & \textbf{0.678} & \textbf{0.216} & 56.0 \\
Student-error weighting & 49.99 & 0.670 & \textbf{0.216} & 55.9 \\
Teacher prompt-sensitivity weighting & \textbf{50.29} & 0.673 & 0.205 & \textbf{56.2} \\
\bottomrule
\end{tabular}}
\end{table}

Both weightings change GenEval by less than the seed-to-seed variation and do not improve COCO CLIP-I or T2I-CompBench, so SIMB uses uniform weights.

\subsection{Robustness to Human Speech, Unseen Speakers, Noise, and Speaking Rate}
\label{app:exp_robust}
\paragraph{Human speech.} Using human-recorded speech from SpokenCOCO~\cite{hsu-etal-2021-text}, SIMB (Ours) achieves an S2I CLIP-I score of 0.653, compared with 0.660 for synthesized speech. SIMB (SFT) achieves corresponding scores of 0.612 and 0.622, respectively.
\paragraph{Voices, noise, and rate.} Table~\ref{tab:app_robust} reports S2I GenEval (4 seeds) under different speech conditions.
\begin{table}[t]
\centering\footnotesize
\setlength{\tabcolsep}{4pt}
\caption{S2I GenEval (4 seeds) under different speech conditions. Retention relative to the training voices in parentheses.}
\label{tab:app_robust}
\begin{tabular}{lcc}
\toprule
Condition & SIMB (SFT) & SIMB (Ours) \\
\midrule
Training voices & 28.39 & 69.86 \\
SpeechT5~\cite{ao2022speecht5} voice & 28.92 (102\%) & 66.91 (96\%) \\
Unseen LibriSpeech speakers & 25.44 (90\%) & 63.13 (90\%) \\
Speaking rate $\times$0.85 & 25.99 (92\%) & 61.02 (87\%) \\
White noise, SNR 10\,dB & 21.38 (75\%) & 56.80 (81\%) \\
Unseen VCTK~\cite{yamagishi2019cstr} speakers & 26.26 (92\%) & 56.30 (81\%) \\
White noise, SNR 5\,dB & 16.80 (59\%) & 46.50 (67\%) \\
\bottomrule
\end{tabular}
\end{table}

SIMB (Ours) outperforms SIMB (SFT) under every condition and retains more of its performance under noise (81\% vs.\ 75\% at 10\,dB). For unseen VCTK speakers and a slower speaking rate, however, it loses a larger fraction of its performance than SIMB (SFT) (81\% vs.\ 92\% and 87\% vs.\ 92\%). We discuss this as a limitation (Appendix~\ref{app:qual_limit}).
Spoken question answering ((I+S)2T) is robust to noise: SEED-Bench~\cite{li2023seed} accuracy is 64.9 / 63.0 / 62.1 for clean / 10\,dB / 5\,dB speech (SIMB (SFT): 38.2 / 40.2 / 40.5).

\subsection{Speech Quality}
\label{app:exp_speechq}
We measure the naturalness of the generated speech with UTMOS22~\cite{saeki2022utmos} on the first 300 COCO Karpathy-test~\cite{karpathy2015deep} images (Table~\ref{tab:app_utmos}).
\begin{table}[t]
\centering\footnotesize
\setlength{\tabcolsep}{4pt}
\caption{UTMOS (\(\uparrow\)) of cascaded I2T2S and direct I2S speech. Models that do not produce speech are omitted.}
\label{tab:app_utmos}
\begin{tabular}{lcc}
\toprule
Model & I2T2S & I2S \\
\midrule
AR-Omni~\cite{cheng2026ar} & 4.10 & 4.14 \\
AnyGPT~\cite{zhan2024anygpt} & 3.47 & 3.41 \\
Dynin-Omni~\cite{kim2026dynin} & 4.11 & 3.59$^\dagger$ \\
HyperCLOVAX-8B-Omni~\cite{team2026hyperclova} & 4.45 & -- \\
SIMB (SFT) & 3.61 & 2.81 \\
SIMB (Ours) & 3.61 & 3.46 \\
\bottomrule
\end{tabular}
\\[2pt]{\scriptsize $^\dagger$ only 10 of 300 samples produced speech.}
\end{table}

For SIMB (Ours), direct I2S remains close to the cascaded I2T2S in naturalness (3.46 vs.\ 3.61).

\subsection{Comparison with an External ASR Cascade}
\label{app:exp_asr_cascade}
We also compare direct S2I with a cascade that uses a strong external ASR model.
The spoken GenEval prompts are transcribed with Whisper-large-v2~\cite{radford2023robust} and the transcripts are given to the same frozen T2I pathway of SIMB.
With the same T2I generation script and 4 seeds, this cascade reaches 70.46, while the ground-truth text prompts reach 77.26. This script differs from the official Janus-Pro implementation used for the T2I rows of Table~\ref{tab:image_generation}, so the two T2I scores are not identical. Whisper reproduces 242 of the 553 prompts exactly.
Direct S2I of SIMB (Ours) reaches 69.86 (Table~\ref{tab:image_generation}), on par with the external-ASR cascade without a separate ASR model.

\subsection{Spoken Answers to Spoken Questions}
\label{app:exp_is2s}
We evaluate the direct (I+S)2S pathway, which answers a spoken question about an image in speech, on SEED-Bench and MM-Vet~\cite{yu2023mm}.
On SEED-Bench, the model answers in words instead of choosing an option letter, and the answer is mapped to an option as in Appendix~\ref{app:eval_protocol}. On MM-Vet, answers are open-ended and scored with the official MM-Vet grading prompt, using Qwen2.5-7B-Instruct~\cite{qwen2025qwen25technicalreport} as the grader.
Spoken answers are transcribed with Whisper-large-v2~\cite{radford2023robust} before scoring, and Table~\ref{tab:app_is2s} compares them with the text answers of (I+S)2T to the same questions for SIMB (Ours).
Direct (I+S)2S is not yet functional. For SIMB (Ours), 89\% (SEED-Bench) and 93\% (MM-Vet) of the spoken answers are transcribed as filler words such as ``you'' or ``thank you'', indicating that the pathway mostly produces no intelligible speech.
We discuss this as a limitation (Appendix~\ref{app:qual_limit}).
\begin{table}[t]
\centering\footnotesize
\setlength{\tabcolsep}{4pt}
\caption{Text answers ((I+S)2T) and direct spoken answers ((I+S)2S) of SIMB (Ours) to spoken questions. SEED-Bench: accuracy with free-form answers. MM-Vet: score with Qwen2.5-7B-Instruct as the grader (not comparable to GPT-4-graded MM-Vet scores). Higher is better (\(\uparrow\)).}
\label{tab:app_is2s}
\begin{tabular}{lcc}
\toprule
Benchmark & (I+S)2T & (I+S)2S \\
\midrule
SEED-Bench & 52.91 & 0.53 \\
MM-Vet & 9.59 & 1.24 \\
\bottomrule
\end{tabular}
\end{table}

\subsection{Feature-Level Distillation}
\label{app:exp_featkd}
We also tested whether aligning intermediate hidden states of the speech-conditioned pathway with those of the text-conditioned pathway helps on top of output distillation.
Both experiments were run on earlier checkpoints, and each compares two runs that differ only in the alignment loss (Table~\ref{tab:app_featkd}).
\paragraph{S2I.} During Student-Output Distillation, we add a loss that aligns the hidden states of the student with those of the teacher:
$1-\cos\big(H_{a\rightarrow b}-H^{\varnothing}_{a\rightarrow b},\, H_b-H^{\varnothing}_b\big)$.
$H_{a\rightarrow b}$ denotes the hidden states of the student, the S2I pathway.
$H_b$ denotes the hidden states of the teacher, the T2I pathway.
The superscript $\varnothing$ denotes the hidden states obtained with an empty prompt, which are subtracted so that the loss compares only the change caused by the prompt.
The loss is averaged over layers 12, 15, 18, 21, and 24 and added with weight 0.5.
The loss is effective at its own objective. After 2K steps, the cosine similarity between these student and teacher differences on held-out prompts is 0.47, compared with 0.24 without the loss (measured after 5K steps). Nevertheless, GenEval and T2I-CompBench change by less than the seed-to-seed variation.
\paragraph{(I+S)2T.} During Teacher-Output Distillation, we apply the same idea with (I+S)2T as the student and (I+T)2T as the teacher.
At the answer positions, we add the MSE between the student and teacher hidden states at layers 8, 16, and 24.
After 1K steps, GQA~\cite{hudson2019gqa} accuracy changes by only 0.4 points (38.75 vs.\ 39.15).
\begin{table}[t]
\centering\footnotesize
\setlength{\tabcolsep}{4pt}
\caption{Adding a hidden-state alignment loss on earlier checkpoints. Each pair differs only in the alignment loss. Top: S2I during Student-Output Distillation, 2K steps. GenEval: mean of 4 seeds. T2I-CompBench: mean of the six categories (1 seed). Bottom: (I+S)2T during Teacher-Output Distillation, 1K steps.}
\label{tab:app_featkd}
\begin{tabular}{lcc}
\toprule
S2I & GenEval (\(\uparrow\)) & T2I-CompBench (\(\uparrow\)) \\
\midrule
Without alignment & 57.30 & 0.190 \\
With alignment & 58.12 & 0.193 \\
\midrule
(I+S)2T & \multicolumn{2}{c}{GQA (\(\uparrow\))} \\
\midrule
Without alignment & \multicolumn{2}{c}{38.75} \\
With alignment & \multicolumn{2}{c}{39.15} \\
\bottomrule
\end{tabular}
\end{table}

Hidden-state alignment therefore brings no gain over output distillation alone, and SIMB does not use it.

\section{Qualitative Results and Limitations}
\label{app:qual}

\subsection{Additional Qualitative Examples}
\label{app:qual_examples}
\begin{figure*}[p]
\centering
\includegraphics[width=\linewidth]{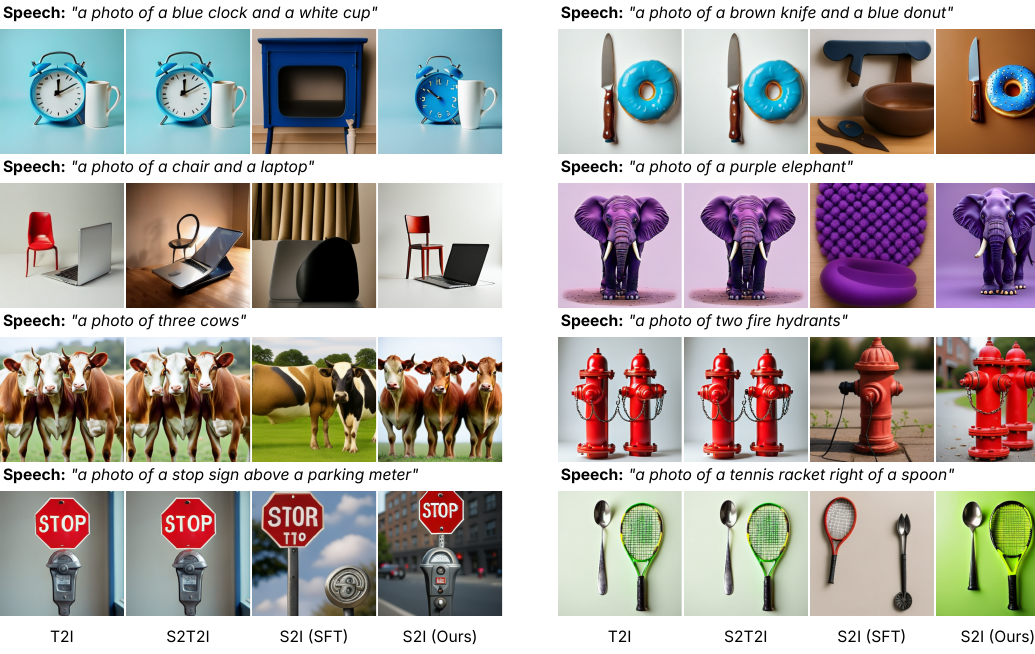}
\caption{Additional S2I examples on spoken GenEval prompts. From left: T2I with the caption, S2T2I through the model's own transcript, direct S2I with SIMB (SFT), and direct S2I with SIMB (Ours).}
\label{fig:app_s2i_qual}
\vspace{10pt}
\includegraphics[width=\linewidth]{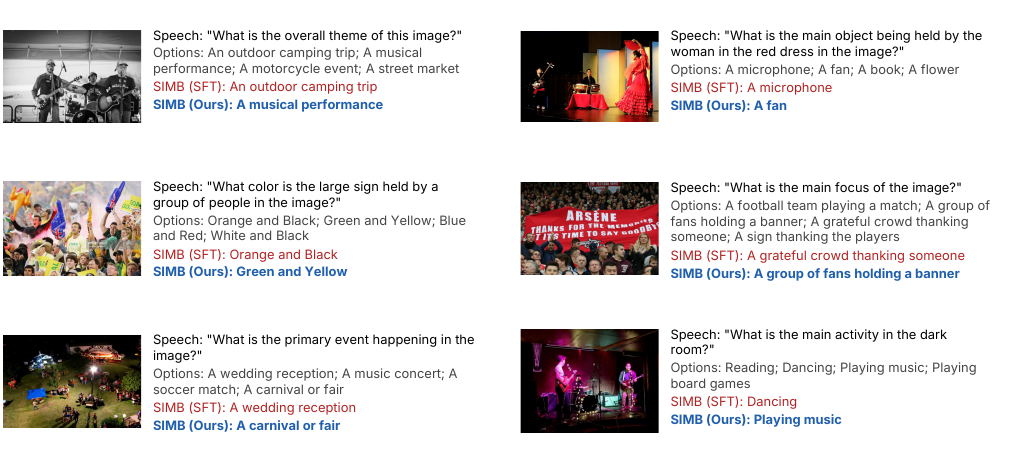}
\caption{(I+S)2T answers to spoken questions on SEED-Bench. The question is given in speech and the options in text. The text answers of SIMB (SFT) and SIMB (Ours) are shown.}
\label{fig:app_vqa_qual}
\end{figure*}

Figure~\ref{fig:app_s2i_qual} shows additional S2I examples on spoken GenEval~\cite{ghosh2023geneval} prompts in the format of Figure~\ref{fig:s2i_example}, and Figure~\ref{fig:app_vqa_qual} shows (I+S)2T answers on SEED-Bench~\cite{li2023seed}.
% Figures 5 and 6 in one float so that both fit on a single page (two separate figure* floats cannot share a page top).

\subsection{Limitations}
\label{app:qual_limit}
\paragraph{Direct vs.\ cascaded pathways.} While direct S2I matches or exceeds S2T2I on CLIP-I and GenEval, it remains below S2T2I on four of the six T2I-CompBench categories (Table~\ref{tab:image_generation}). Direct I2S and (I+S)2T remain below their cascaded counterparts I2T2S and (I+S2T)2T (Tables~\ref{tab:image_to_speech} and~\ref{tab:image_understanding}), indicating room for improving transfer to these pathways.
\paragraph{Speaker robustness.} S2I performance decreases for unseen speakers and a slower speaking rate (Appendix~\ref{app:exp_robust}). Training with more diverse and human speech is a natural extension.
\paragraph{Spoken answers.} The direct (I+S)2S pathway, which answers spoken questions in speech, is not yet functional (Appendix~\ref{app:exp_is2s}). Spoken answers can currently be obtained only by converting (I+S)2T answers with the T2S pathway.
\paragraph{Answer format.} The direct (I+S)2T pathway is trained mostly with short answers and does not yet produce long free-form answers as well as the cascade.

\end{document}